\documentclass{article}
\usepackage[dblblindworkshop, final]{neurips_2026}
\workshoptitle{The Fourth Workshop on UniReps: Unifying Representations in Neural Models 2026}

\makeatletter
\renewcommand{\@noticestring}{\@workshoptitle.}
\makeatother

\usepackage[utf8]{inputenc}
\usepackage[T1]{fontenc}
\usepackage{hyperref}
\hypersetup{hidelinks,pdfcreator={},pdfproducer={}}
\usepackage{url}
\usepackage{booktabs}
\usepackage{amsfonts,amsmath,amssymb}
\usepackage{nicefrac}
\usepackage{microtype}
\usepackage{xcolor}
\usepackage{graphicx}
\usepackage{multirow}
\usepackage[capitalise,noabbrev]{cleveref}

\newcommand{\nHMixMOneIdCider}{68.7}  

\newcommand{\nHMixMOneIdRone}{63.9}  

\newcommand{\nHMixOneOneScaleCider}{51.8}  

\newcommand{\nHMixOneOneScaleRone}{63.4}  

\newcommand{\nHMixOneThreeScaleCider}{27.0}  

\newcommand{\nHMixOneThreeScaleRone}{49.7}  

\newcommand{\nHMixOneFiveScaleCider}{17.6}  

\newcommand{\nHMixOneFiveScaleRone}{48.3}  

\newcommand{\nHMixOneSixScaleCider}{14.1}  

\newcommand{\nHMixOneSixScaleRone}{42.9}  

\newcommand{\nHMixOneSevenScaleCider}{4.6}  

\newcommand{\nHMixOneSevenScaleRone}{24.2}  

\newcommand{\nHMixOneScaleCider}{72.1}  

\newcommand{\nHMixOneScaleRone}{64.8}  

\newcommand{\nHMixThreeScaleCider}{83.1}  

\newcommand{\nHMixThreeScaleRone}{66.5}  

\newcommand{\nHMixFiveScaleCider}{94.8}  

\newcommand{\nHMixFiveScaleRone}{68.4}  

\newcommand{\nHMixSevenScaleCider}{108.2}  

\newcommand{\nHMixSevenScaleRone}{69.6}  

\newcommand{\nHMixNineScaleCider}{117.7}  

\newcommand{\nHMixNineScaleRone}{72.3}  

\newcommand{\nHPiFiveMOneIdCider}{0.0}  

\newcommand{\nHPiFiveMOneIdRone}{0.2}  

\newcommand{\nHPiFiveOneOneAffineCider}{52.9}  

\newcommand{\nHPiFiveOneOneAffineRone}{25.3}  

\newcommand{\nHPiFiveOneOneOrthoCider}{45.1}  

\newcommand{\nHPiFiveOneOneOrthoRone}{27.3}  

\newcommand{\nHPiFiveOneOneScaleCider}{6.5}  

\newcommand{\nHPiFiveOneOneScaleRone}{24.9}  

\newcommand{\nHPiFiveOneThreeAffineCider}{29.9}  

\newcommand{\nHPiFiveOneThreeAffineRone}{12.9}  

\newcommand{\nHPiFiveOneThreeOrthoCider}{28.0}  

\newcommand{\nHPiFiveOneThreeOrthoRone}{15.5}  

\newcommand{\nHPiFiveOneThreeScaleCider}{2.6}  

\newcommand{\nHPiFiveOneThreeScaleRone}{4.9}  

\newcommand{\nHPiFiveOneFiveAffineCider}{39.1}  

\newcommand{\nHPiFiveOneFiveAffineRone}{17.7}  

\newcommand{\nHPiFiveOneFiveOrthoCider}{22.1}  

\newcommand{\nHPiFiveOneFiveOrthoRone}{12.6}  

\newcommand{\nHPiFiveOneFiveScaleCider}{0.8}  

\newcommand{\nHPiFiveOneFiveScaleRone}{9.7}  

\newcommand{\nHPiFiveOneSixAffineCider}{35.3}  

\newcommand{\nHPiFiveOneSixAffineRone}{15.5}  

\newcommand{\nHPiFiveOneSixOrthoCider}{10.5}  

\newcommand{\nHPiFiveOneSixOrthoRone}{5.9}  

\newcommand{\nHPiFiveOneSixScaleCider}{0.1}  

\newcommand{\nHPiFiveOneSixScaleRone}{0.9}  

\newcommand{\nHPiFiveOneSevenAffineCider}{26.6}  

\newcommand{\nHPiFiveOneSevenAffineRone}{11.0}  

\newcommand{\nHPiFiveOneSevenOrthoCider}{0.3}  

\newcommand{\nHPiFiveOneSevenOrthoRone}{0.2}  

\newcommand{\nHPiFiveOneSevenScaleCider}{0.1}  

\newcommand{\nHPiFiveOneSevenScaleRone}{0.9}  

\newcommand{\nHPiFiveOneAffineCider}{45.0}  

\newcommand{\nHPiFiveOneAffineRone}{33.9}  

\newcommand{\nHPiFiveOneIdCider}{26.8}  

\newcommand{\nHPiFiveOneIdRone}{16.5}  

\newcommand{\nHPiFiveOneOrthoCider}{31.3}  

\newcommand{\nHPiFiveOneOrthoRone}{24.9}  

\newcommand{\nHPiFiveOneScaleCider}{13.7}  

\newcommand{\nHPiFiveOneScaleRone}{11.7}  

\newcommand{\nHPiFiveThreeAffineCider}{54.6}  

\newcommand{\nHPiFiveThreeAffineRone}{36.1}  

\newcommand{\nHPiFiveThreeOrthoCider}{62.4}  

\newcommand{\nHPiFiveThreeOrthoRone}{41.5}  

\newcommand{\nHPiFiveThreeScaleCider}{18.0}  

\newcommand{\nHPiFiveThreeScaleRone}{14.3}  

\newcommand{\nHPiFiveFiveAffineCider}{57.3}  

\newcommand{\nHPiFiveFiveAffineRone}{37.3}  

\newcommand{\nHPiFiveFiveIdCider}{22.3}  

\newcommand{\nHPiFiveFiveIdRone}{18.4}  

\newcommand{\nHPiFiveFiveOrthoCider}{60.4}  

\newcommand{\nHPiFiveFiveOrthoRone}{40.5}  

\newcommand{\nHPiFiveFiveScaleCider}{10.3}  

\newcommand{\nHPiFiveFiveScaleRone}{9.8}  

\newcommand{\nHPiFiveSevenAffineCider}{60.0}  

\newcommand{\nHPiFiveSevenAffineRone}{34.5}  

\newcommand{\nHPiFiveSevenOrthoCider}{59.3}  

\newcommand{\nHPiFiveSevenOrthoRone}{37.0}  

\newcommand{\nHPiFiveSevenScaleCider}{21.6}  

\newcommand{\nHPiFiveSevenScaleRone}{19.3}  

\newcommand{\nHPiFiveNineAffineCider}{57.9}  

\newcommand{\nHPiFiveNineAffineRone}{32.5}  

\newcommand{\nHPiFiveNineIdCider}{1.5}  

\newcommand{\nHPiFiveNineIdRone}{4.7}  

\newcommand{\nHPiFiveNineNoiseScaleCider}{0.0}  

\newcommand{\nHPiFiveNineOrthoCider}{35.3}  

\newcommand{\nHPiFiveNineOrthoRone}{24.5}  

\newcommand{\nHPiFiveNineScaleCider}{26.9}  

\newcommand{\nHPiFiveNineScaleRone}{39.7}  

\newcommand{\nHPiZeroMOneIdCider}{0.8}  

\newcommand{\nHPiZeroMOneIdRone}{0.1}  

\newcommand{\nHPiZeroOneOneAffineCider}{11.4}  

\newcommand{\nHPiZeroOneOneAffineRone}{2.0}  

\newcommand{\nHPiZeroOneOneOrthoCider}{5.3}  

\newcommand{\nHPiZeroOneOneOrthoRone}{1.0}  

\newcommand{\nHPiZeroOneOneScaleCider}{0.8}  

\newcommand{\nHPiZeroOneOneScaleRone}{0.2}  

\newcommand{\nHPiZeroOneThreeAffineCider}{4.9}  

\newcommand{\nHPiZeroOneThreeAffineRone}{0.5}  

\newcommand{\nHPiZeroOneThreeOrthoCider}{1.9}  

\newcommand{\nHPiZeroOneThreeOrthoRone}{0.2}  

\newcommand{\nHPiZeroOneThreeScaleCider}{0.2}  

\newcommand{\nHPiZeroOneThreeScaleRone}{0.1}  

\newcommand{\nHPiZeroOneFiveAffineCider}{2.3}  

\newcommand{\nHPiZeroOneFiveAffineRone}{0.3}  

\newcommand{\nHPiZeroOneFiveOrthoCider}{0.0}  

\newcommand{\nHPiZeroOneFiveOrthoRone}{0.2}  

\newcommand{\nHPiZeroOneFiveScaleCider}{0.4}  

\newcommand{\nHPiZeroOneFiveScaleRone}{0.1}  

\newcommand{\nHPiZeroOneSixAffineCider}{0.8}  

\newcommand{\nHPiZeroOneSixAffineRone}{0.3}  

\newcommand{\nHPiZeroOneSixOrthoCider}{0.2}  

\newcommand{\nHPiZeroOneSixOrthoRone}{0.2}  

\newcommand{\nHPiZeroOneSixScaleCider}{0.0}  

\newcommand{\nHPiZeroOneSixScaleRone}{0.1}  

\newcommand{\nHPiZeroOneSevenAffineCider}{0.0}  

\newcommand{\nHPiZeroOneSevenAffineRone}{0.2}  

\newcommand{\nHPiZeroOneSevenOrthoCider}{0.0}  

\newcommand{\nHPiZeroOneSevenOrthoRone}{0.2}  

\newcommand{\nHPiZeroOneSevenScaleCider}{0.0}  

\newcommand{\nHPiZeroOneSevenScaleRone}{0.3}  

\newcommand{\nHPiZeroOneAffineCider}{16.4}  

\newcommand{\nHPiZeroOneAffineRone}{6.9}  

\newcommand{\nHPiZeroOneIdCider}{5.2}  

\newcommand{\nHPiZeroOneIdRone}{3.3}  

\newcommand{\nHPiZeroOneOrthoCider}{15.1}  

\newcommand{\nHPiZeroOneOrthoRone}{5.9}  

\newcommand{\nHPiZeroOneScaleCider}{5.9}  

\newcommand{\nHPiZeroOneScaleRone}{2.6}  

\newcommand{\nHPiZeroThreeAffineCider}{16.5}  

\newcommand{\nHPiZeroThreeAffineRone}{5.5}  

\newcommand{\nHPiZeroThreeOrthoCider}{13.6}  

\newcommand{\nHPiZeroThreeOrthoRone}{3.8}  

\newcommand{\nHPiZeroThreeScaleCider}{3.7}  

\newcommand{\nHPiZeroThreeScaleRone}{2.1}  

\newcommand{\nHPiZeroFiveAffineCider}{16.8}  

\newcommand{\nHPiZeroFiveAffineRone}{4.9}  

\newcommand{\nHPiZeroFiveIdCider}{1.3}  

\newcommand{\nHPiZeroFiveIdRone}{0.6}  

\newcommand{\nHPiZeroFiveOrthoCider}{13.9}  

\newcommand{\nHPiZeroFiveOrthoRone}{3.7}  

\newcommand{\nHPiZeroFiveScaleCider}{2.0}  

\newcommand{\nHPiZeroFiveScaleRone}{0.8}  

\newcommand{\nHPiZeroSevenAffineCider}{17.3}  

\newcommand{\nHPiZeroSevenAffineRone}{4.1}  

\newcommand{\nHPiZeroSevenOrthoCider}{13.0}  

\newcommand{\nHPiZeroSevenOrthoRone}{2.4}  

\newcommand{\nHPiZeroSevenScaleCider}{1.2}  

\newcommand{\nHPiZeroSevenScaleRone}{0.5}  

\newcommand{\nHPiZeroNineAffineCider}{15.4}  

\newcommand{\nHPiZeroNineAffineRone}{3.5}  

\newcommand{\nHPiZeroNineIdCider}{0.9}  

\newcommand{\nHPiZeroNineIdRone}{0.5}  

\newcommand{\nHPiZeroNineOrthoCider}{9.5}  

\newcommand{\nHPiZeroNineOrthoRone}{2.1}  

\newcommand{\nHPiZeroNineScaleCider}{1.0}  

\newcommand{\nHPiZeroNineScaleRone}{0.5}  

\newcommand{\nRPiFiveOneSevenIdCider}{0.0}  

\newcommand{\nNatPiFiveCider}{8.1}  

\newcommand{\nPgRone}{63.6}  

\newcommand{\nExRhMixMOneIdCider}{64.5}  
\newcommand{\nExRhMixMOneIdRone}{62.3}  
\newcommand{\nExRhPiFiveMOneIdCider}{0.0}  
\newcommand{\nExRhPiFiveMOneIdRone}{0.3}  
\newcommand{\nExRhPiZeroMOneIdCider}{47.4}  
\newcommand{\nExRhPiZeroMOneIdRone}{64.0}  
\newcommand{\nExRnMixMOneIdCider}{58.0}  
\newcommand{\nExRnMixMOneIdRone}{69.7}  
\newcommand{\nExRnPiFiveMOneIdCider}{58.7}  
\newcommand{\nExRnPiFiveMOneIdRone}{69.0}  
\newcommand{\nExRnPiZeroMOneIdCider}{60.0}  
\newcommand{\nExRnPiZeroMOneIdRone}{67.7}  
\newcommand{\nExNHPiFiveOneSixNoiseAffineCider}{0.0}  
\newcommand{\nExNHPiFiveOneSixNoiseAffineRone}{0.0}  
\newcommand{\nExNHPiFiveOneSevenAffineShufCider}{2.0}  
\newcommand{\nExNHPiFiveOneSevenAffineShufRone}{1.0}  
\newcommand{\nExNHPiFiveOneSevenNoiseAffineCider}{0.0}  
\newcommand{\nExNHPiFiveOneSevenNoiseAffineRone}{0.7}  
\newcommand{\nExNHPiFiveOneNoiseCider}{0.0}  
\newcommand{\nExNHPiFiveOneNoiseRone}{1.3}  
\newcommand{\nExNHPiFiveThreeNoiseOrthoCider}{0.0}  
\newcommand{\nExNHPiFiveThreeNoiseOrthoRone}{0.3}  
\newcommand{\nExNHPiFiveThreeOrthoShufCider}{6.8}  
\newcommand{\nExNHPiFiveThreeOrthoShufRone}{2.0}  
\newcommand{\nExNHPiFiveFiveNoiseOrthoCider}{0.0}  
\newcommand{\nExNHPiFiveFiveNoiseOrthoRone}{0.7}  
\newcommand{\nExNHPiFiveSevenNoiseOrthoCider}{0.0}  
\newcommand{\nExNHPiFiveSevenNoiseOrthoRone}{0.3}  
\newcommand{\nExNHPiZeroFiveNoiseAffineCider}{0.0}  
\newcommand{\nExNHPiZeroFiveNoiseAffineRone}{0.7}  
\newcommand{\nExNHPiZeroSevenNoiseAffineCider}{0.0}  
\newcommand{\nExNHPiZeroSevenNoiseAffineRone}{0.7}  
\newcommand{\nPromptDescribeHPiFiveNineOrthoCider}{14.1}  
\newcommand{\nPromptDescribeHPiFiveNineOrthoRone}{9.0}  
\newcommand{\nPromptDescribeNatPiFiveCider}{11.8}  
\newcommand{\nPromptDescribeNatPiFiveRone}{38.7}  
\newcommand{\nPromptDescribeNatPiZeroCider}{0.0}  
\newcommand{\nPromptDescribeNatPiZeroRone}{0.3}  
\newcommand{\nPromptDescribePgCider}{48.9}  
\newcommand{\nPromptDescribePgRone}{69.3}  
\newcommand{\nPromptQuestionHPiFiveNineOrthoCider}{17.5}  
\newcommand{\nPromptQuestionHPiFiveNineOrthoRone}{13.0}  
\newcommand{\nPromptQuestionNatPiFiveCider}{88.0}  
\newcommand{\nPromptQuestionNatPiFiveRone}{46.0}  
\newcommand{\nPromptQuestionNatPiZeroCider}{0.0}  
\newcommand{\nPromptQuestionNatPiZeroRone}{0.7}  
\newcommand{\nPromptQuestionPgCider}{20.9}  
\newcommand{\nPromptQuestionPgRone}{21.0}  
\newcommand{\nPromptNoNewlineHPiFiveNineOrthoCider}{34.0}  
\newcommand{\nPromptNoNewlineHPiFiveNineOrthoRone}{31.7}  
\newcommand{\nPromptNoNewlineNatPiFiveCider}{0.5}  
\newcommand{\nPromptNoNewlineNatPiFiveRone}{2.0}  
\newcommand{\nPromptNoNewlineNatPiZeroCider}{0.0}  
\newcommand{\nPromptNoNewlineNatPiZeroRone}{0.3}  
\newcommand{\nPromptNoNewlinePgCider}{43.2}  
\newcommand{\nPromptNoNewlinePgRone}{67.7}  
\newcommand{\nPromptSentenceHPiFiveNineOrthoCider}{35.0}  
\newcommand{\nPromptSentenceHPiFiveNineOrthoRone}{32.3}  
\newcommand{\nPromptSentenceNatPiFiveCider}{30.8}  
\newcommand{\nPromptSentenceNatPiFiveRone}{39.0}  
\newcommand{\nPromptSentenceNatPiZeroCider}{0.0}  
\newcommand{\nPromptSentenceNatPiZeroRone}{0.0}  
\newcommand{\nPromptSentencePgCider}{42.2}  
\newcommand{\nPromptSentencePgRone}{53.0}  
\newcommand{\nGreyHPiFiveNineAffineCider}{0.5}  
\newcommand{\nGreyHPiFiveNineAffineMism}{0.5}  
\newcommand{\nGreyHPiFiveNineAffineRone}{0.3}  
\newcommand{\nGreyHPiFiveNineAffineEmpty}{0}  
\newcommand{\nGreyHPiFiveNineOrthoCider}{1.0}  
\newcommand{\nGreyHPiFiveNineOrthoMism}{1.0}  
\newcommand{\nGreyHPiFiveNineOrthoRone}{0.3}  
\newcommand{\nGreyHPiFiveNineOrthoEmpty}{0}  
\newcommand{\nGreyHPiFiveNineScaleCider}{1.6}  
\newcommand{\nGreyHPiFiveNineScaleMism}{1.6}  
\newcommand{\nGreyHPiFiveNineScaleRone}{0.3}  
\newcommand{\nGreyHPiFiveNineScaleEmpty}{0}  
\newcommand{\nGreyHPiZeroNineAffineCider}{1.1}  
\newcommand{\nGreyHPiZeroNineAffineMism}{1.1}  
\newcommand{\nGreyHPiZeroNineAffineRone}{0.3}  
\newcommand{\nGreyHPiZeroNineAffineEmpty}{0}  
\newcommand{\nGreyHPiZeroNineOrthoCider}{1.5}  
\newcommand{\nGreyHPiZeroNineOrthoMism}{1.5}  
\newcommand{\nGreyHPiZeroNineOrthoRone}{0.3}  
\newcommand{\nGreyHPiZeroNineOrthoEmpty}{0}  
\newcommand{\nGreyPgCider}{0.0}  
\newcommand{\nGreyPgMism}{0.0}  
\newcommand{\nGreyPgRone}{0.3}  
\newcommand{\nGreyPgEmpty}{0}  
\newcommand{\nLenSixtyNatPiFiveCider}{0.9}  
\newcommand{\nLenSixtyNatPiFiveMism}{0.2}  
\newcommand{\nLenSixtyNatPiFiveRone}{29.3}  
\newcommand{\nLenSixtyNatPiFiveEmpty}{19}  
\newcommand{\nLenSixtyPgCider}{58.5}  
\newcommand{\nLenSixtyPgMism}{1.2}  
\newcommand{\nLenSixtyPgRone}{69.7}  
\newcommand{\nLenSixtyPgEmpty}{0}  
\newcommand{\nPadNatPiFiveMaskPadCider}{2.7}  
\newcommand{\nFreshCapHPiFiveNineAffineCider}{60.7}  
\newcommand{\nFreshCapRMixOneSixIdMaskPadCider}{69.3}  
\newcommand{\nFreshCapRMixOneSixScaleMaskPadCider}{69.9}  
\newcommand{\nFreshCapRPiFiveOneSevenIdMaskSubpadCider}{0.0}  
\newcommand{\nFreshCapRPiZeroOneSixIdMaskPadCider}{0.0}  
\newcommand{\nFreshCapRPiZeroOneSixScaleMaskPadCider}{0.0}  
\newcommand{\nFreshCapRPiZeroOneSevenIdMaskPadCider}{48.7}  
\newcommand{\nFreshCapRPiZeroOneSevenIdMaskSubpadCider}{48.7}  
\newcommand{\nFreshCapRhPiFiveMOneIdMaskPadCider}{0.0}  
\newcommand{\nFreshCapRnPiFiveMOneIdMaskPadCider}{58.2}  
\newcommand{\nFreshCapPgMaskPadCider}{57.7}  
\newcommand{\nFreshGreyHPiFiveNineAffineCider}{0.4}  
\newcommand{\wMixAllblocks}{0.08}  
\newcommand{\wMixHead}{0.05}  
\newcommand{\wMixNorm}{0.01}  
\newcommand{\wPiZeroAllblocks}{0.46}  
\newcommand{\wPiZeroHead}{0.01}  
\newcommand{\wPiZeroNorm}{0.04}  
\newcommand{\wPiFiveAllblocks}{0.94}  
\newcommand{\wPiFiveHead}{0.28}  
\newcommand{\wPiFiveNorm}{0.10}  
\newcommand{\ciCleanN}{336}
\newcommand{\wsPiZeroBlocks}{0.36}  
\newcommand{\wsPiZeroHead}{0.01}  
\newcommand{\wsPiFiveBlocks}{0.58}  
\newcommand{\wsPiFiveHead}{0.28}  
\newcommand{\wsMixBlocks}{0.07}  
\newcommand{\wsMixHead}{0.05}  
\newcommand{\wsPiFastBlocks}{0.57}  
\newcommand{\wsPiFastHead}{0.08}  
\newcommand{\wPiFastAllblocks}{0.94}  
\newcommand{\wPiFastHead}{0.08}  
\newcommand{\gpWeightDecay}{10^{-10}}  
\newcommand{\lcPrefixMaxRelErr}{1.1\times10^{-5}}  
\newcommand{\thCapRPiZeroOneSevenIdMaskPadCider}{48.3}  
\newcommand{\thCapSNogradPiZeroOneSixIdMaskPadCider}{0.0}  
\newcommand{\thCapSMNogradPiFiveOneSixIdMaskPadCider}{0.0}  
\newcommand{\thCapSMNogradMixOneSixIdMaskPadCider}{0.0}  
\newcommand{\thCapPgMaskPadCider}{55.4}  
\newcommand{\thCapBOneSevenPiZeroOneSixIdMaskPadCider}{0.0}  
\newcommand{\thCapBOneSevenPiFiveOneSixIdMaskPadCider}{0.0}  
\newcommand{\thCapHPiZeroNineTrainedShufRone}{0.2}  
\newcommand{\thCapHPiZeroNineTrainedRone}{16.1}  
\newcommand{\thCapHPiFiveNineTrainedRone}{62.1}  
\newcommand{\thCapHPiFastNineTrainedRone}{15.7}  
\newcommand{\thCapHPgNineTrainedRone}{71.0}  
\newcommand{\thCapHPiFastNineTrainedShufRone}{0.1}  
\newcommand{\thProbePgMOneObj}{82.2}  
\newcommand{\thProbePgMOneClip}{96.3}  
\newcommand{\thProbePgNineObj}{81.4}  
\newcommand{\thProbePgNineClip}{97.2}  
\newcommand{\thProbePgOneSevenObj}{82.9}  
\newcommand{\thProbePgOneSevenClip}{97.2}  
\newcommand{\thProbePiZeroMOneObj}{53.1}  
\newcommand{\thProbePiZeroMOneClip}{34.1}  
\newcommand{\thProbePiZeroNineObj}{47.1}  
\newcommand{\thProbePiZeroNineClip}{23.8}  
\newcommand{\thProbePiZeroOneSevenObj}{23.9}  
\newcommand{\thProbePiZeroOneSevenClip}{5.2}  
\newcommand{\thProbeRandMOneObj}{82.2}  
\newcommand{\thProbeRandMOneClip}{96.3}  
\newcommand{\thProbeRandNineObj}{77.1}  
\newcommand{\thProbeRandNineClip}{86.8}  
\newcommand{\thProbeRandOneSevenObj}{76.5}  
\newcommand{\thProbeRandOneSevenClip}{85.1}  
\newcommand{\thProbeMixMOneObj}{84.4}  
\newcommand{\thProbeMixMOneClip}{95.0}  
\newcommand{\thProbeMixNineObj}{85.3}  
\newcommand{\thProbeMixNineClip}{95.2}  
\newcommand{\thProbeMixOneSevenObj}{87.0}  
\newcommand{\thProbeMixOneSevenClip}{91.2}  
\newcommand{\thProbePiFiveMOneObj}{77.5}  
\newcommand{\thProbePiFiveMOneClip}{69.9}  
\newcommand{\thProbePiFiveNineObj}{78.9}  
\newcommand{\thProbePiFiveNineClip}{72.1}  
\newcommand{\thProbePiFiveOneSevenObj}{79.9}  
\newcommand{\thProbePiFiveOneSevenClip}{71.7}  
\newcommand{\thProbePiFastMOneObj}{51.8}  
\newcommand{\thProbePiFastMOneClip}{29.8}  
\newcommand{\thProbePiFastNineObj}{43.8}  
\newcommand{\thProbePiFastNineClip}{19.6}  
\newcommand{\thProbePiFastOneSevenObj}{34.3}  
\newcommand{\thProbePiFastOneSevenClip}{11.7}  
\newcommand{\thNImages}{900}  
\newcommand{\thNFold}{300}  
\newcommand{\fitScalePiFiveNine}{0.32}  
\newcommand{\thBlockSevenDispRatioPiFive}{1.4}  
\newcommand{\freshRhPiFiveSubOnlyN}{1{,}496}  
\newcommand{\woCanonNatMixCider}{143.4}  
\newcommand{\wvRelPiZeroSig}{0.17}  
\newcommand{\wvSIPiZeroSig}{0.06}  
\newcommand{\wvRelPiZeroProj}{1.12}  
\newcommand{\wvSIPiZeroProj}{0.59}  
\newcommand{\wvRelPiFiveSig}{0.36}  
\newcommand{\wvSIPiFiveSig}{0.10}  
\newcommand{\wvRelPiFiveProj}{2.77}  
\newcommand{\wvSIPiFiveProj}{0.78}  
\newcommand{\wvRelPiFastSig}{0.34}  
\newcommand{\wvSIPiFastSig}{0.09}  
\newcommand{\wvRelPiFastProj}{2.68}  
\newcommand{\wvSIPiFastProj}{0.78}  
\newcommand{\wvRelMixSig}{0.03}  
\newcommand{\wvSIMixSig}{0.01}  
\newcommand{\wvRelMixProj}{0.17}  
\newcommand{\wvSIMixProj}{0.16}  
\newcommand{\ccGemmaPgPiZeroSeedZeroExcl}{218}  
\newcommand{\ccGemmaPgPiZeroSeedZeroDescExcl}{0}  
\newcommand{\ccGemmaPgPiFiveSeedZeroExcl}{95}  
\newcommand{\ccGemmaPgPiFiveSeedZeroDescExcl}{0}  
\newcommand{\ccGemmaPgPiZeroSeedThreeExcl}{252}  
\newcommand{\ccGemmaPgPiZeroSeedThreeDescExcl}{0}  
\newcommand{\ccGemmaPgPiFiveSeedThreeExcl}{110}  
\newcommand{\ccGemmaPgPiFiveSeedThreeDescExcl}{0}  
\newcommand{\ccGemmaPgMixSeedZeroExcl}{171}  
\newcommand{\ccGemmaPgMixSeedZeroDescExcl}{2}  
\newcommand{\ccGemmaPgMixSeedThreeExcl}{198}  
\newcommand{\ccGemmaPgMixSeedThreeDescExcl}{4}  
\newcommand{\ccMixTwoSeedPiZero}{235}  
\newcommand{\ccMixTwoSeedMix}{184.5}  
\newcommand{\ccMixTwoSeedEffect}{50.5}  
\pdftrailerid{}
\newcommand{\civ}[1]{\csname ci#1Diff\endcsname{} [\csname ci#1Lo\endcsname, \csname ci#1Hi\endcsname]}
\newcommand{\thci}[1]{\csname thCI#1Diff\endcsname{} [\csname thCI#1Lo\endcsname, \csname thCI#1Hi\endcsname]}
 
\title{Why does $\pi_0$ forget to speak? Model stitching locates different captioning failures in $\pi_0$ and $\pi_{0.5}$}
\newcommand{\aff}[1]{\textsuperscript{\normalfont #1}}

\author{%
  \textbf{Raahim Arbaz}\aff{1}\quad
  \textbf{Muhammad Ibrahim Khalid}\aff{1,2}\quad
  \textbf{Walid Khalid}\aff{1,3}\\[2pt]
  \textbf{Eury Raza}\aff{1}\quad
  \textbf{Daneyal Rafique}\aff{1}\quad
  \textbf{Irtaza Khalid}\aff{1}\\[6pt]
  \aff{1}Gray Scrubs AI\\
  \aff{2}The Hong Kong University of Science and Technology\\
  \aff{3}Lahore University of Management Sciences\\[2pt]
  \texttt{\{raahim,ibrahim,waleed\}@grayscrubsai.com}
}

\begin{document}
\maketitle
 
\begin{abstract}
Fine-tuning a vision-language model (VLM) into a vision-language-action model (VLA) for robot control often costs the model its language output. Three descendants of PaliGemma show this: $\pi_0$ and $\pi_0$-FAST write no COCO captions, and yet $\pi_{0.5}$ captions when asked a plain question - which naturally begs the question: where in the network is the loss? We use functional diffing with the parent as a fixed reader to swap each descendant's output layers into PaliGemma, feed its intermediate hidden states into PaliGemma's upper layers through linear maps, and probe those states for image content, with the key tests pre-registered on COCO sets. We find that the losses sit in different places. Whilst $\pi_0$'s output layers still caption from PaliGemma's hidden states, its image tokens carry less linearly decodable object content, so its loss lies upstream of the readout. In contrast, PaliGemma captions from $\pi_{0.5}$'s mid-network state after a single rescaling, but $\pi_{0.5}$'s output head no longer reads PaliGemma's states, so its loss lies at the head and the prompt. We also find that sparse crosscoder feature counts could not make this distinction our loss attribution strategy is independent of training choice.
\end{abstract}
 
\section{Introduction}
\label{sec:intro}
 
\begin{figure}[t]
\centering
\includegraphics[width=0.85\linewidth]{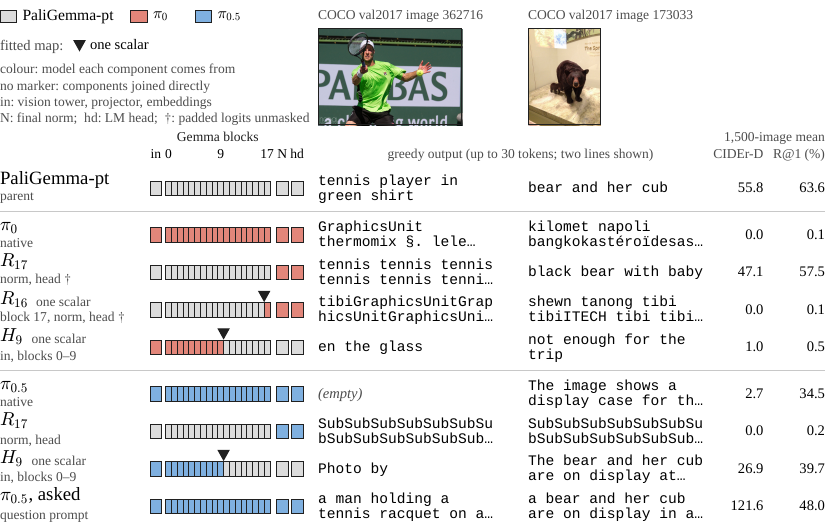}
\caption{\textbf{\boldmath $\pi_0$ fails below its head, $\pi_{0.5}$ at its head and prompt.}
Each row mixes parts of two models: $R_\ell$ runs PaliGemma up to block $\ell$ and lets the descendant finish, and $H_\ell$ does the reverse.
PaliGemma largely keeps captioning with $\pi_0$'s output layers ($R_{17}$) but not with $\pi_{0.5}$'s.
Conversely, PaliGemma can caption from $\pi_{0.5}$'s mid-network state ($H_9$) but not from $\pi_0$'s. CIDEr-D~\citep{vedantam2015cider} measures agreement with human captions; R@1 is how often CLIP picks the right image from the caption (chance 0.2\%). Further details can be found in App.~\cref{app:examples}.}
\label{fig:teaser}
\end{figure}
 
Fine-tuning a VLM into a VLA~\citep{zitkovich2023rt2,kim2024openvla,black2024pi0,black2025pi05} often erodes the parent's language output~\citep{driess2025ki,hancock2026actions}. In this paper, we specifically look at three PaliGemma-3B~\citep{beyer2024paligemma} descendants, $\pi_0$~\citep{black2024pi0} and $\pi_0$-FAST~\citep{pertsch2025fast} that we observe to write no COCO captions under PaliGemma's \texttt{caption en} prompt or a plain question, while $\pi_{0.5}$~\citep{black2025pi05} writes long web-style text and captions when asked a plain question. We try to diagnose why this is the case for these 2 descendants of PaliGemma using functional model diffing with the parent as a fixed reader on image-text datasets.
 
The loss could sit in three places: (a) the \emph{representation} has lost image content, or holds it in a form downstream layers cannot use; (b) the \emph{readout} no longer turns intact content into words; or (c) the \emph{prompt interface} has changed, so the model captions only when asked differently. Benchmarks that score one prompt through the model's own head~\citep{hancock2026actions} cannot separate these.
Probes~\citep{haon2025mechanistic} test whether content is present and Centered Kernel Alignment (CKA) drift~\citep{shi2026vlatrace,kornblith2019similarity} how far it moved, but neither tests whether downstream computation can still \emph{use} it. In contrast, stitching~\citep{lenc2015understanding,bansal2021stitching} tests exactly that and has diagnosed forgetting elsewhere~\citep{kalb2022causes,chaudhury2026forgetting} and we leverage the technique and apply it to VLAs.
 
With the parent as a fixed reader, we feed a descendant's hidden state through a fitted linear map into PaliGemma's remaining layers and ask whether PaliGemma can caption from it. Swapping output layers tests the \emph{readout}, a second prompt tests the \emph{interface}, and linear probes test for \emph{image content}. To check that captions really come from the image, we compare against controls that remove it, and test on held-out COCO data. Our main findings are that the two models, $\pi_0$ and $\pi_{0.5}$, break in different places: (\cref{fig:teaser}).
\begin{itemize}
    \item In $\pi_0$, the output layers are unaffected: swapping PaliGemma's internal states can still enable captioning. The problem however manifests earlier in the model layers, in what $\pi_0$'s image representations carry where we find that its image tokens carry less linearly decodable content and are at most weakly usable by the parent.
    \item $\pi_{0.5}$ is the opposite. PaliGemma can caption from its internal states almost as is, but $\pi_{0.5}$'s own output head no longer understands PaliGemma's internal states, and it only captions when prompted differently. 
\end{itemize}
We also tried popular feature-level comparison techniques using sparse crosscoders~\citep{lindsey2024crosscoders}, which failed to delineate between the two cases.
 
\section{Method}
\label{sec:method}
 
\paragraph{Models.}
\label{sec:method_models}
The parent $p$ is PaliGemma-3B \texttt{pt-224}. We load the released $\pi_0$, $\pi_0$-FAST and $\pi_{0.5}$ backbones without their action experts, which leaves image and prompt processing unchanged (\cref{app:loadercheck}).
$\pi_0$ trains its backbone jointly with a flow-matching action expert, $\pi_0$-FAST predicts discrete action tokens through its language head, and $\pi_{0.5}$ adds vision-language co-training and Knowledge Insulation, which blocks action-expert gradients from the backbone~\citep{driess2025ki,physicalintelligence2025openpi}.
As a sanity check, we also include PaliGemma-mix, a fine-tune of the same parent that can still caption.
Note that we found that the released weights don't fully match the published training: some of $\pi_0$'s weights changed even though its stated objective shouldn't have altered them, and $\pi_{0.5}$ may have started from an already-updated PaliGemma (\cref{app:gradpath}). So we restrict our claims to just the released checkpoints and not their training recipes.
 
All models share one architecture: an input stage $E$ (SigLIP vision encoder, projector, embeddings), Gemma blocks $B_0,\dots,B_{17}$, a final norm $N$ and an output head $O$.
We call $N$ and $O$ together the \emph{readout}.
 
\paragraph{Stitching.}
\label{sec:method_hybrids}
For descendant $v$ and depth $\ell$, the hybrid
\begin{equation}
\label{eq:hybrid}
H^v_\ell = O^p\circ N^p\circ B^p_{17}\circ\dots\circ B^p_{\ell+1}\circ T\circ B^v_{\ell}\circ\dots\circ B^v_{0}\circ E^v
\end{equation}
runs the descendant through block $\ell$, applies a map $T$, and finishes in the parent.
The mirror $R^v_\ell$ swaps the roles, and $R^v_{17}$, PaliGemma with the descendant's readout, is the \emph{readout swap}.
 
\paragraph{Maps.}
\label{sec:method_maps}
 

We try four maps, each more flexible than the last, all fitted on 200 training images (\cref{app:maps}):
the \emph{identity} (no change);
a \emph{one-scalar} map, $T(h)=s\,h$, which only rescales that is needed because $\pi_{0.5}$'s block-9 states are about three times larger than the parent's ($s=\fitScalePiFiveNine$);
a \emph{Procrustes} map, $T(h)=s\,hQ+b$, which adds a rotation $Q$ and an offset $b$;
and a \emph{ridge affine} map, $T(h)=hW+b$, a full linear map fitted by regularized least squares.
Because the maps are also fitted on caption tokens, the more flexible ones can pick up COCO caption style on their own.
The one-scalar map has almost no room for this, so it is our main test.
A working stitch then should allow the parent to \emph{use} the descendant's states.

\paragraph{Probes, trained maps and controls.}
\label{sec:method_probes}
\label{sec:method_controls}
To test whether image content is present at all, we fit \emph{linear probes} (ridge regression) on the image tokens at a given block, averaged over tokens.
The probes predict either which COCO objects are in the image, scored by mean average precision (mAP), or the image's CLIP embedding, scored by whether it retrieves the right image (recall).
We also train a \emph{caption-trained map}: a linear map at block 9, optimized to make the frozen parent produce the correct captions.
Its control is the same map trained on mismatched image--caption pairs.
We also control for gains that might come from the image (cf. App.~\cref{app:grey}).

\paragraph{Data, metrics and tests.}
\label{sec:setup}
We evaluate on COCO val2017~\citep{lin2014coco}: 200 images for map fitting, 300 for validation, and three test sets, each of three folds, held out from all earlier runs (\cref{app:registry}) with greedy decoding. For metrics, we use CIDEr-D and CLIP R@1.  CIDEr-D~\citep{vedantam2015cider} ($\times100$) scores caption quality but rewards COCO style and cannot tell a specific caption from a fluent generic one. CLIP R@1~\citep{radford2021clip} measures whether the caption retrieves its own image within the fold. We keep the criteria fixed at the start: typically a CIDEr-D gain $\ge$10 beyond the fold spread, controls clear of the method, and a minimum R@1. We keep a claim only if paired bootstrap 95\% confidence intervals exclude zero, on all images and on images outside the Karpathy training split, to guard against COCO exposure (\cref{app:clean}). Note that \emph{CIDEr-D}~\citep{vedantam2015cider} compares a caption $c$ with the $m$ human references $\{s_j\}$ for its image.
Each sentence is represented by a vector $g^n(\cdot)$ of TF-IDF-weighted $n$-gram counts, where rare $n$-grams contribute more.
Here the IDF is computed over the references of the images being scored.
\begin{equation}
\mathrm{CIDEr\text{-}D}_n(c)=\frac{10}{m}\sum_{j=1}^{m} e^{-\frac{(\ell_c-\ell_{s_j})^2}{2\sigma^2}}\,
\frac{\min\!\big(g^n(c),g^n(s_j)\big)\cdot g^n(s_j)}{\lVert g^n(c)\rVert\,\lVert g^n(s_j)\rVert},
\end{equation}
where $\ell$ is sentence length with $n=4$ grams in this paper. Also, \emph{Recall@1} checks whether a caption identifies its own image among $N=1$ candidates using CLIP embeddings for image captions.

\section{Results}
\label{sec:results}

Full results can be found in the appendix in \Cref{tab:gates} that lists every condition and control. We will mention the main takeaways here.

\subsection{Does the readout still work?}
\label{sec:res_head}
For $\pi_0$, yes.
Its head is nearly identical to the parent's, and PaliGemma with $\pi_0$'s readout ($R^{\pi_0}_{17}$) still captions (\nFreshCapRPiZeroOneSevenIdMaskPadCider{} CIDEr-D).
Adding $\pi_0$'s last block as well ($R^{\pi_0}_{16}$) drops the score to \nFreshCapRPiZeroOneSixScaleMaskPadCider{} and brings back $\pi_0$'s unrelated vocabulary, while the same swap with PaliGemma-mix's last block keeps \nFreshCapRMixOneSixScaleMaskPadCider.
But $\pi_{0.5}$'s last block, which changed \thBlockSevenDispRatioPiFive{} times as much, hurts just as badly.
And giving $\pi_0$ the parent's last block and readout ($H^{\pi_0}_{16}$) does not rescue it, though it works for $\pi_{0.5}$ (\nHPiFiveOneSixAffineCider{} CIDEr-D).
So $\pi_0$'s problem is not just at the top (\cref{app:block17}).

For $\pi_{0.5}$, no.
PaliGemma with $\pi_{0.5}$'s readout scores only \nRPiFiveOneSevenIdCider{} CIDEr-D, below both the parent and the $\pi_0$ swap.
The norm is unaffected and with $\pi_{0.5}$'s head alone, PaliGemma writes nothing but ``Sub'' for \freshRhPiFiveSubOnlyN{} of 1{,}500 images, and blocking that token just moves the collapse to another (``pick'').
$\pi_0$-FAST's readout also fails, at least 10 CIDEr-D below the parent.

\subsection{Can the parent use the descendants' internal states?}
\label{sec:res_rep}
\begin{figure}[t]
\centering
\includegraphics[width=\linewidth]{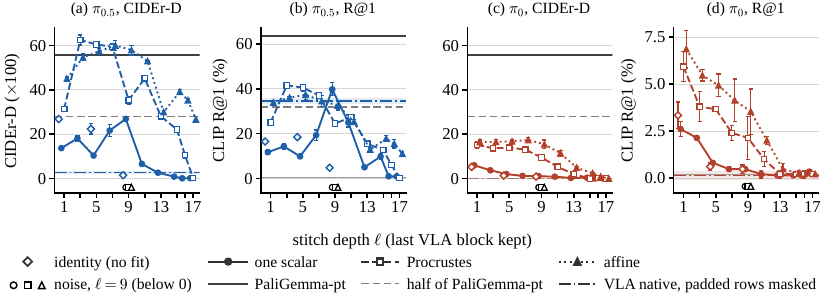}
\caption{\textbf{Stitching across depth.} Each point runs the descendant up to block $\ell$, maps its state, and lets PaliGemma finish; $\pi_{0.5}$ in (a, b), $\pi_0$ in (c, d). Lines: PaliGemma, half its score, and native descendants; markers below zero: noise control. PaliGemma can read $\pi_{0.5}$'s states up to block 11, but $\pi_0$'s only weakly.}
\label{fig:depth}
\end{figure}

For $\pi_{0.5}$, largely yes.
Rescaling $\pi_{0.5}$'s block-9 state by a single number lets PaliGemma caption at \nHPiFiveNineScaleRone\% R@1, about three-fifths of the parent's \nPgRone\%, and slightly above $\pi_{0.5}$ on its own, though this margin is not robust to possible COCO exposure).
The captions depend on the image: noise gives \nHPiFiveNineNoiseScaleCider{} CIDEr-D, grey images give chance retrieval, and maps fitted on mismatched images do poorly. More flexible maps raise CIDEr-D but not retrieval, suggesting they mostly learn caption style. However this is barely possible for $\pi_0$ whose block-9 Procrustes stitch reaches only \nHPiZeroNineOrthoRone\% R@1, below $\pi_{0.5}$ and, on validation, below our pre-set 5\% threshold.

\subsection{Further checks}
\label{sec:res_content}
\label{sec:res_prompt}
\label{sec:res_neg}
\label{sec:res_cc}
\label{sec:method_cc}
Linear probes recover less object information from $\pi_0$'s block-9 image tokens than from PaliGemma's (36.8 mAP points), with most of the gap already at the vision encoder; $\pi_0$-FAST shows a similar drop and $\pi_{0.5}$ none.
Some content survives, though, since a trained linear map can still extract it.
Changing the prompt to \emph{What is in this image?} fixes $\pi_{0.5}$'s empty or overly long outputs but not $\pi_0$'s or $\pi_0$-FAST's.
Two other explanations do not hold up: blocking $\pi_{0.5}$'s action tokens has no reliable effect. We also tested sparse crosscoder feature counts on surgical video~\citep{ozsoy2025mmor} but found that it cannot separate $\pi_0$ from PaliGemma-mix, which still captions (cf. App.~\cref{app:ccmix}).

\section{Discussion and limitations}
\label{sec:discussion}
\label{sec:limitations}
Fine-tuning a VLM into a VLA can break captioning in different places.
In $\pi_0$, the output layers still work, but its image representations carry less usable content, so the damage is upstream.
In $\pi_{0.5}$, the internal representations remain readable by the parent, but its output head no longer understands them, and a different prompt is needed to get captions out. We found that weight changes don't predict this: $\pi_0$'s weights moved less than $\pi_{0.5}$'s, yet only $\pi_{0.5}$'s states are readable by the parent. Our study is limited to COCO captioning under a few prompts, not general language ability or robot control.
We only used linear readers, so some content we missed may still be present and we did not test on diverse captioning datasets.
 
\bibliographystyle{plainnat}
\bibliography{bib/method,bib/related}
 
\appendix


\section{Related work}
\label{sec:related}

\paragraph{Model stitching and model diffing.}
Model stitching tests representational compatibility through the task performance of a hybrid that joins one network's lower layers to another's upper layers with a fitted map~\citep{lenc2015understanding,bansal2021stitching,csiszarik2021similarity}. CKA~\citep{kornblith2019similarity} and relative representations~\citep{moschella2023relative} compare latent spaces without a downstream task. Closed-form maps such as Procrustes translate latent spaces without training~\citep{maiorca2023latent}, and a single linear map lets a frozen language model caption from an image encoder~\citep{merullo2023linearly}. Model diffing compares base and fine-tuned models. Sparse crosscoders flag dictionary features whose decoder norm sits in one model~\citep{lindsey2024crosscoders,jiralerspong2026dfc}, but under an L1 penalty they can mark shared concepts as exclusive, which BatchTopK reduces~\citep{minder2025crosscoders,bussmann2024batchtopk}. These studies diff language models or join separately trained networks; we diff a VLM against its VLA descendents. Another class of representational steering/adaption is via model activation engineering~\citep{zou2025, steering-vectors}. 

\paragraph{Stitching and forgetting.}
Language-model forgetting has been read as lost task alignment~\citep{zheng2025spurious} or as a shift in the task inferred from a prompt~\citep{kotha2024understanding}. This is generally a manifestation of out-of-distribution misgeneralization that is well studied in literature~\citep{sys-gen-iclr-2025, lake-and-baroni-sys-gen} and mitigated crudely with co-training mixtures during general robot policy training~\citep{black2025pi05}.  In continual segmentation, stitching trained lower layers to original upper layers shows old-class features reassigned to background rather than forgotten~\citep{kalb2022causes}, and stitch profiles compare training schemes~\citep{kalb2023principles}. Resetting top blocks to pre-task weights locates forgetting in top layers~\citep{ramasesh2021anatomy}, and stitches with and without a fitted map separate drifted from destroyed knowledge~\citep{chaudhury2026forgetting}. Other work patches fine-tuned activations into base models~\citep{prakash2024finetuning,zhou2026same}, swaps base and fine-tuned blocks~\citep{dumas2025diffing,zhao2026layerwise}, or carries hidden states across a model family with affine maps~\citep{ghandeharioun2024patchscopes} or a tuned lens~\citep{belrose2023eliciting}. We apply stitching and stitch profiles to VLAs fine-tuned from a VLM.

\paragraph{Language loss in VLAs.}
VLAs fine-tuned from a VLM emit actions either as vocabulary tokens, which FAST assigns to the least-used ids~\citep{zitkovich2023rt2,pertsch2025fast}, or through a flow-matching action expert~\citep{black2024pi0}. $\pi_{0.5}$ adds vision-language co-training~\citep{black2025pi05}, and Knowledge Insulation reports better language following than the $\pi_0$ recipe~\citep{driess2025ki}. The $\pi_{0.5}$ base checkpoint scores low on VQA~\citep{hancock2026actions}, and ChatVLA reads a robot-only VLA's collapse as misalignment rather than lost knowledge~\citep{zhou2025chatvla}. Semantic concepts persist in the feed-forward value vectors of a PaliGemma-based VLA~\citep{haon2025mechanistic}, and linear probes find answer information in intermediate VLA layers that fades toward the output~\citep{kachaev2026does}. Narrow multimodal fine-tuning biases captions toward new-task answer tokens~\citep{zhu2025how}. Under matched-layer CKA, $\pi_{0.5}$'s text representations drift further from PaliGemma's than its vision representations do~\citep{shi2026vlatrace}, though that study does not evaluate $\pi_0$. Where CKA compares geometry, we read the VLAs through their parent.

\section{Full results}
\label{app:fulltable}
\Cref{tab:gates} lists every captioning arm and control on the first test set, \cref{tab:third} every arm read on the third set, and \cref{tab:depthsweep} the values plotted in \cref{fig:depth}. $\pi_0$-FAST is \texttt{openpi}'s \texttt{pi0\_fast\_base} (\cref{app:loadercheck}).

\begin{table}[h]
\centering
\small
\caption{\textbf{Full captioning results on the first test set.}
Mean $\pm$ SD over three 500-image test folds (R@1 chance 0.2\%).
$H^v_\ell$ runs $v$ to block $\ell$, a map, then PaliGemma-pt. $R^v_{17}$ is PaliGemma-pt with $v$'s norm and head.
PaliGemma-mix, fine-tuned on tasks including COCO captions, is possibly exposed.
Controls (norm-matched noise, shuffled-pair fits) should score low; mismatched-ref.\ scores against another image's references.
The penultimate block asks \emph{What is in this image?}, and the last masks the 64 padded head rows (\cref{app:pad}).}
\label{tab:gates}
\resizebox{\linewidth}{!}{\renewcommand{\arraystretch}{1.1}
\begin{tabular}{@{}lrrrr@{}}
\toprule
Model or hybrid & CIDEr-D $\uparrow$ & Mismatched-ref.\ CIDEr-D $\downarrow$ & CLIP R@1 (\%) $\uparrow$ & Empty (\%) \\
\midrule
PaliGemma-pt (parent) & 55.8{\scriptsize$\pm$0.4} & 1.1{\scriptsize$\pm$0.1} & 63.6{\scriptsize$\pm$0.4} & 0 \\
PaliGemma-mix (benign fine-tune) & 13.7{\scriptsize$\pm$0.5} & 0.7{\scriptsize$\pm$0.0} & 40.5{\scriptsize$\pm$4.6} & 0 \\
$\pi_{0.5}$ native & 8.1{\scriptsize$\pm$0.5} & 0.5{\scriptsize$\pm$0.1} & 23.5{\scriptsize$\pm$1.4} & 17{\scriptsize$\pm$1} \\
$\pi_{0.5}$ native, FAST ids masked & 8.2{\scriptsize$\pm$0.5} & 0.5{\scriptsize$\pm$0.1} & 23.7{\scriptsize$\pm$1.2} & 17{\scriptsize$\pm$1} \\
$\pi_0$ native & 0.0 & 0.0 & 0.3{\scriptsize$\pm$0.1} & 0 \\
\midrule
$H^{\pi_{0.5}}_9$, one scalar & 26.9{\scriptsize$\pm$0.7} & 0.8{\scriptsize$\pm$0.3} & 39.7{\scriptsize$\pm$2.9} & 4{\scriptsize$\pm$1} \\
$H^{\pi_{0.5}}_9$, Procrustes & 35.3{\scriptsize$\pm$1.8} & 1.5{\scriptsize$\pm$0.4} & 24.5{\scriptsize$\pm$0.5} & 0 \\
$H^{\pi_{0.5}}_9$, affine & 57.9{\scriptsize$\pm$2.2} & 1.7{\scriptsize$\pm$0.3} & 32.5{\scriptsize$\pm$2.0} & 0 \\
$H^{\pi_{0}}_9$, one scalar & 1.0{\scriptsize$\pm$0.1} & 0.4{\scriptsize$\pm$0.0} & 0.5{\scriptsize$\pm$0.1} & 0 \\
$H^{\pi_{0}}_9$, Procrustes & 9.5{\scriptsize$\pm$0.6} & 2.9{\scriptsize$\pm$0.3} & 2.1{\scriptsize$\pm$1.1} & 0 \\
$H^{\pi_{0}}_9$, affine & 15.4{\scriptsize$\pm$1.9} & 2.5{\scriptsize$\pm$0.5} & 3.5{\scriptsize$\pm$1.2} & 0 \\
\midrule
$H^{\mathrm{mix}}_9$, one scalar & 117.7{\scriptsize$\pm$11.5} & 2.6{\scriptsize$\pm$0.2} & 72.3{\scriptsize$\pm$2.8} & 0 \\
$H^{\mathrm{mix}}_{13}$, one scalar & 27.0{\scriptsize$\pm$1.9} & 1.2{\scriptsize$\pm$0.1} & 49.7{\scriptsize$\pm$3.7} & 0 \\
\midrule
$H^{\pi_{0.5}}_9$, noise (norm after one scalar) & 0.0 & 0.0 & 0.1{\scriptsize$\pm$0.1} & 2{\scriptsize$\pm$0} \\
$H^{\pi_{0.5}}_9$, noise (norm after Procrustes) & 0.0 & 0.0 & 0.3{\scriptsize$\pm$0.1} & 2{\scriptsize$\pm$0} \\
$H^{\pi_{0.5}}_9$, noise (norm after affine) & 0.0 & 0.0 & 0.1{\scriptsize$\pm$0.1} & 2{\scriptsize$\pm$0} \\
$H^{\pi_{0.5}}_9$, Procrustes fit on shuffled pairs & 4.3{\scriptsize$\pm$0.5} & 1.6{\scriptsize$\pm$0.4} & 0.7{\scriptsize$\pm$0.3} & 0 \\
$H^{\pi_{0.5}}_9$, affine fit on shuffled pairs & 2.5{\scriptsize$\pm$0.1} & 2.0{\scriptsize$\pm$0.1} & 0.7{\scriptsize$\pm$0.4} & 0 \\
$H^{\pi_{0}}_9$, noise (norm after affine) & 0.0 & 0.0 & 0.3{\scriptsize$\pm$0.1} & 2{\scriptsize$\pm$0} \\
$H^{\pi_{0}}_9$, Procrustes fit on shuffled pairs & 2.2{\scriptsize$\pm$0.1} & 1.9{\scriptsize$\pm$0.1} & 0.0 & 0 \\
$H^{\pi_{0}}_9$, affine fit on shuffled pairs & 2.3{\scriptsize$\pm$0.1} & 2.1{\scriptsize$\pm$0.2} & 0.4{\scriptsize$\pm$0.2} & 0 \\
\midrule
PaliGemma with $\pi_{0.5}$'s final norm + head ($R^{\pi_{0.5}}_{17}$) & 0.0 & 0.0 & 0.2{\scriptsize$\pm$0.0} & 0 \\
PaliGemma with $\pi_{0}$'s final norm + head ($R^{\pi_{0}}_{17}$) & 47.1{\scriptsize$\pm$2.4} & 1.2{\scriptsize$\pm$0.1} & 57.5{\scriptsize$\pm$1.4} & 0 \\
\midrule
$\pi_{0.5}$ native, asked \emph{What is in this image?} & 84.5{\scriptsize$\pm$2.9} & 2.7{\scriptsize$\pm$0.2} & 32.9{\scriptsize$\pm$1.7} & 0 \\
PaliGemma-pt, same question & 19.8{\scriptsize$\pm$0.1} & 0.5{\scriptsize$\pm$0.2} & 17.3{\scriptsize$\pm$0.5} & 0 \\
$\pi_0$ native, same question & 0.0 & 0.0 & 0.3{\scriptsize$\pm$0.1} & 0 \\
\midrule
$\pi_{0.5}$ native, padded rows masked & 2.7{\scriptsize$\pm$0.5} & 0.2{\scriptsize$\pm$0.0} & 34.5{\scriptsize$\pm$1.2} & 16{\scriptsize$\pm$0} \\
$\pi_{0.5}$ native, asked, padded rows masked & 121.6{\scriptsize$\pm$5.0} & 3.7{\scriptsize$\pm$0.5} & 48.0{\scriptsize$\pm$2.3} & 0 \\
$\pi_0$ native, padded rows masked & 0.0 & 0.0 & 0.1{\scriptsize$\pm$0.2} & 0 \\
\bottomrule
\end{tabular}
}
\end{table}

\begin{table}[h]
\centering
\small
\caption{\textbf{Full captioning results on the third set.} Means over three folds of \thNFold{} images (\thNImages{} total), CIDEr-D $\times100$, and R@1 among the fold's \thNFold{} images (chance 0.33\%). Indented rows add to, or control, the row above. Padded head rows are masked wherever a VLA head is used.}
\label{tab:third}
\resizebox{\linewidth}{!}{
\begin{tabular}{@{}lcccc@{}}
\toprule
Configuration & CIDEr-D & Mismatched-ref. & R@1 (\%) & Empty (\%) \\
\midrule
\multicolumn{5}{@{}l}{\emph{E18--E20: block-17 subsets and whole block (\texttt{caption en})}} \\
PaliGemma-pt & 55.4 $\pm$ 4.7 & 1.0 & 70.8 $\pm$ 3.6 & 0 \\
$R^{\pi_0}_{17}$ (final norm and head of $\pi_0$) & 48.3 $\pm$ 4.6 & 1.2 & 64.8 $\pm$ 3.2 & 0 \\
\quad + $\pi_0$'s block-17 no-gradient subset (E18 method) & 0.0 $\pm$ 0.0 & 0.0 & 0.4 $\pm$ 0.4 & 0 \\
\quad + same subset, size-matched toward $\pi_{0.5}$ & 0.0 $\pm$ 0.0 & 0.0 & 0.3 $\pm$ 0.0 & 0 \\
\quad + same subset, size-matched along mix & 0.0 $\pm$ 0.0 & 0.0 & 0.7 $\pm$ 0.3 & 0 \\
\quad + $\pi_0$'s block-17 K/V and input norm (E19 method) & 48.9 $\pm$ 5.1 & 1.1 & 64.7 $\pm$ 0.9 & 0 \\
\quad + same subset, size-matched toward $\pi_{0.5}$ & 43.2 $\pm$ 4.1 & 1.2 & 61.2 $\pm$ 1.6 & 0 \\
\quad + same subset, size-matched along mix & 46.2 $\pm$ 5.5 & 0.9 & 60.9 $\pm$ 1.6 & 0 \\
PaliGemma-pt with mix's norm, head and block-17 no-gradient subset & 67.7 $\pm$ 5.3 & 1.6 & 62.3 $\pm$ 3.0 & 0 \\
PaliGemma-pt with mix's norm, head and block-17 K/V subset & 58.4 $\pm$ 5.7 & 1.3 & 63.3 $\pm$ 1.5 & 0 \\
PaliGemma-pt with $\pi_0$'s block 17 (E20 method) & 0.0 $\pm$ 0.0 & 0.0 & 0.2 $\pm$ 0.2 & 0 \\
PaliGemma-pt with $\pi_{0.5}$'s block 17 & 0.0 $\pm$ 0.0 & 0.0 & 0.3 $\pm$ 0.3 & 0 \\
PaliGemma-pt with $\pi_0$'s block 17, one scalar & 0.0 $\pm$ 0.0 & 0.0 & 0.3 $\pm$ 0.3 & 0 \\
PaliGemma-pt with $\pi_{0.5}$'s block 17, one scalar & 0.0 $\pm$ 0.0 & 0.0 & 0.4 $\pm$ 0.5 & 0 \\
PaliGemma-pt with mix's block 17 & 57.6 $\pm$ 7.1 & 1.0 & 65.6 $\pm$ 2.3 & 0 \\
PaliGemma-pt with $\pi_0$-FAST's block 17 & 0.0 $\pm$ 0.0 & 0.0 & 0.3 $\pm$ 0.0 & 50 \\
PaliGemma-pt with $\pi_0$-FAST's block 17, one scalar & 0.0 $\pm$ 0.0 & 0.0 & 0.3 $\pm$ 0.3 & 1 \\
\midrule
\multicolumn{5}{@{}l}{\emph{E21, E22: $\pi_0$-FAST stitch and readout (\texttt{caption en})}} \\
native $\pi_0$-FAST & 0.0 $\pm$ 0.0 & 0.0 & 0.3 $\pm$ 0.0 & 0 \\
native $\pi_0$-FAST, FAST ids masked & 0.1 $\pm$ 0.0 & 0.1 & 0.4 $\pm$ 0.5 & 0 \\
$H^{\pi_0\text{-FAST}}_9$, one scalar (E21 method) & 1.2 $\pm$ 0.1 & 0.3 & 0.8 $\pm$ 0.2 & 0 \\
\quad noise control & 0.0 $\pm$ 0.0 & 0.0 & 0.6 $\pm$ 0.7 & 3 \\
\quad Procrustes fitted on shuffled pairs & 1.1 $\pm$ 0.2 & 1.1 & 0.7 $\pm$ 0.3 & 0 \\
$R^{\pi_0\text{-FAST}}_{17}$ (E22 method) & 0.0 $\pm$ 0.0 & 0.0 & 2.6 $\pm$ 1.0 & 0 \\
\midrule
\multicolumn{5}{@{}l}{\emph{E23: \emph{What is in this image?}}} \\
PaliGemma-pt & 19.7 $\pm$ 1.4 & 0.3 & 23.3 $\pm$ 2.9 & 0 \\
native $\pi_{0.5}$ & 125.0 $\pm$ 6.8 & 3.9 & 56.9 $\pm$ 2.3 & 0 \\
native $\pi_0$ & 0.0 $\pm$ 0.0 & 0.0 & 0.2 $\pm$ 0.4 & 0 \\
native $\pi_0$-FAST & 0.0 $\pm$ 0.0 & 0.0 & 0.3 $\pm$ 0.0 & 0 \\
native $\pi_0$-FAST, FAST ids masked & 0.1 $\pm$ 0.0 & 0.1 & 0.2 $\pm$ 0.4 & 0 \\
\midrule
\multicolumn{5}{@{}l}{\emph{E24, E24b: caption-trained block-9 maps (\texttt{caption en})}} \\
$H^{\mathrm{pt}}_9$, trained (PaliGemma ceiling) & 138.4 $\pm$ 6.5 & 3.6 & 71.0 $\pm$ 2.6 & 0 \\
$H^{\pi_{0.5}}_9$, trained & 126.2 $\pm$ 7.0 & 3.8 & 62.1 $\pm$ 4.2 & 0 \\
\quad trained on shuffled pairs & 6.8 $\pm$ 0.5 & 6.9 & 0.8 $\pm$ 0.5 & 0 \\
native $\pi_0$ & 0.0 $\pm$ 0.0 & 0.0 & 0.2 $\pm$ 0.2 & 0 \\
$H^{\pi_0}_9$, closed-form ridge affine & 15.7 $\pm$ 1.5 & 2.7 & 5.6 $\pm$ 2.1 & 0 \\
$H^{\pi_0}_9$, trained (E24 method) & 57.2 $\pm$ 2.0 & 4.8 & 16.1 $\pm$ 2.4 & 0 \\
\quad trained on shuffled pairs & 6.8 $\pm$ 0.8 & 5.6 & 0.2 $\pm$ 0.2 & 0 \\
\quad trained and run on noise input & 0.2 $\pm$ 0.1 & 0.2 & 0.3 $\pm$ 0.0 & 41 \\
\quad noise after the trained map & 0.0 $\pm$ 0.0 & 0.0 & 0.2 $\pm$ 0.2 & 3 \\
$H^{\pi_0\text{-FAST}}_9$, closed-form ridge affine & 16.9 $\pm$ 1.6 & 2.1 & 6.1 $\pm$ 1.2 & 0 \\
$H^{\pi_0\text{-FAST}}_9$, trained (E24b method) & 56.6 $\pm$ 0.5 & 4.9 & 15.7 $\pm$ 0.6 & 0 \\
\quad trained on shuffled pairs & 7.0 $\pm$ 0.7 & 7.3 & 0.1 $\pm$ 0.2 & 0 \\
\quad trained and run on noise input & 0.2 $\pm$ 0.1 & 0.1 & 0.1 $\pm$ 0.2 & 46 \\
\quad noise after the trained map & 0.0 $\pm$ 0.0 & 0.0 & 0.4 $\pm$ 0.2 & 3 \\
\bottomrule
\end{tabular}
}
\end{table}

\begin{table}[h]
\centering
\caption{\textbf{Captioning and retrieval across stitch depth.}
$H^v_\ell$ means over three 500-image folds of the first test set, as plotted in \cref{fig:depth}.
Scalar is the one-scalar map, affine the ridge affine map, mix PaliGemma-mix. Dashes mark configurations not in the test sweep.}
\label{tab:depthsweep}
\resizebox{\linewidth}{!}{%
\begin{tabular}{@{}lcccccccccc@{}}
\toprule
 & \multicolumn{4}{c}{$v=\pi_{0.5}$} & \multicolumn{4}{c}{$v=\pi_0$} & \multicolumn{2}{c}{$v=\mathrm{mix}$} \\
\cmidrule(lr){2-5}\cmidrule(lr){6-9}\cmidrule(l){10-11}
$\ell$ & identity & scalar & Procrustes & affine & identity & scalar & Procrustes & affine & identity & scalar \\
\midrule
\multicolumn{11}{@{}l}{\emph{CIDEr-D}} \\
$-1$ & \nHPiFiveMOneIdCider & -- & -- & -- & \nHPiZeroMOneIdCider & -- & -- & -- & \nHMixMOneIdCider & -- \\
1 & \nHPiFiveOneIdCider & \nHPiFiveOneScaleCider & \nHPiFiveOneOrthoCider & \nHPiFiveOneAffineCider & \nHPiZeroOneIdCider & \nHPiZeroOneScaleCider & \nHPiZeroOneOrthoCider & \nHPiZeroOneAffineCider & -- & \nHMixOneScaleCider \\
3 & -- & \nHPiFiveThreeScaleCider & \nHPiFiveThreeOrthoCider & \nHPiFiveThreeAffineCider & -- & \nHPiZeroThreeScaleCider & \nHPiZeroThreeOrthoCider & \nHPiZeroThreeAffineCider & -- & \nHMixThreeScaleCider \\
5 & \nHPiFiveFiveIdCider & \nHPiFiveFiveScaleCider & \nHPiFiveFiveOrthoCider & \nHPiFiveFiveAffineCider & \nHPiZeroFiveIdCider & \nHPiZeroFiveScaleCider & \nHPiZeroFiveOrthoCider & \nHPiZeroFiveAffineCider & -- & \nHMixFiveScaleCider \\
7 & -- & \nHPiFiveSevenScaleCider & \nHPiFiveSevenOrthoCider & \nHPiFiveSevenAffineCider & -- & \nHPiZeroSevenScaleCider & \nHPiZeroSevenOrthoCider & \nHPiZeroSevenAffineCider & -- & \nHMixSevenScaleCider \\
9 & \nHPiFiveNineIdCider & \nHPiFiveNineScaleCider & \nHPiFiveNineOrthoCider & \nHPiFiveNineAffineCider & \nHPiZeroNineIdCider & \nHPiZeroNineScaleCider & \nHPiZeroNineOrthoCider & \nHPiZeroNineAffineCider & -- & \nHMixNineScaleCider \\
11 & -- & \nHPiFiveOneOneScaleCider & \nHPiFiveOneOneOrthoCider & \nHPiFiveOneOneAffineCider & -- & \nHPiZeroOneOneScaleCider & \nHPiZeroOneOneOrthoCider & \nHPiZeroOneOneAffineCider & -- & \nHMixOneOneScaleCider \\
13 & -- & \nHPiFiveOneThreeScaleCider & \nHPiFiveOneThreeOrthoCider & \nHPiFiveOneThreeAffineCider & -- & \nHPiZeroOneThreeScaleCider & \nHPiZeroOneThreeOrthoCider & \nHPiZeroOneThreeAffineCider & -- & \nHMixOneThreeScaleCider \\
15 & -- & \nHPiFiveOneFiveScaleCider & \nHPiFiveOneFiveOrthoCider & \nHPiFiveOneFiveAffineCider & -- & \nHPiZeroOneFiveScaleCider & \nHPiZeroOneFiveOrthoCider & \nHPiZeroOneFiveAffineCider & -- & \nHMixOneFiveScaleCider \\
16 & -- & \nHPiFiveOneSixScaleCider & \nHPiFiveOneSixOrthoCider & \nHPiFiveOneSixAffineCider & -- & \nHPiZeroOneSixScaleCider & \nHPiZeroOneSixOrthoCider & \nHPiZeroOneSixAffineCider & -- & \nHMixOneSixScaleCider \\
17 & -- & \nHPiFiveOneSevenScaleCider & \nHPiFiveOneSevenOrthoCider & \nHPiFiveOneSevenAffineCider & -- & \nHPiZeroOneSevenScaleCider & \nHPiZeroOneSevenOrthoCider & \nHPiZeroOneSevenAffineCider & -- & \nHMixOneSevenScaleCider \\
\midrule
\multicolumn{11}{@{}l}{\emph{CLIP R@1 (\%)}} \\
$-1$ & \nHPiFiveMOneIdRone & -- & -- & -- & \nHPiZeroMOneIdRone & -- & -- & -- & \nHMixMOneIdRone & -- \\
1 & \nHPiFiveOneIdRone & \nHPiFiveOneScaleRone & \nHPiFiveOneOrthoRone & \nHPiFiveOneAffineRone & \nHPiZeroOneIdRone & \nHPiZeroOneScaleRone & \nHPiZeroOneOrthoRone & \nHPiZeroOneAffineRone & -- & \nHMixOneScaleRone \\
3 & -- & \nHPiFiveThreeScaleRone & \nHPiFiveThreeOrthoRone & \nHPiFiveThreeAffineRone & -- & \nHPiZeroThreeScaleRone & \nHPiZeroThreeOrthoRone & \nHPiZeroThreeAffineRone & -- & \nHMixThreeScaleRone \\
5 & \nHPiFiveFiveIdRone & \nHPiFiveFiveScaleRone & \nHPiFiveFiveOrthoRone & \nHPiFiveFiveAffineRone & \nHPiZeroFiveIdRone & \nHPiZeroFiveScaleRone & \nHPiZeroFiveOrthoRone & \nHPiZeroFiveAffineRone & -- & \nHMixFiveScaleRone \\
7 & -- & \nHPiFiveSevenScaleRone & \nHPiFiveSevenOrthoRone & \nHPiFiveSevenAffineRone & -- & \nHPiZeroSevenScaleRone & \nHPiZeroSevenOrthoRone & \nHPiZeroSevenAffineRone & -- & \nHMixSevenScaleRone \\
9 & \nHPiFiveNineIdRone & \nHPiFiveNineScaleRone & \nHPiFiveNineOrthoRone & \nHPiFiveNineAffineRone & \nHPiZeroNineIdRone & \nHPiZeroNineScaleRone & \nHPiZeroNineOrthoRone & \nHPiZeroNineAffineRone & -- & \nHMixNineScaleRone \\
11 & -- & \nHPiFiveOneOneScaleRone & \nHPiFiveOneOneOrthoRone & \nHPiFiveOneOneAffineRone & -- & \nHPiZeroOneOneScaleRone & \nHPiZeroOneOneOrthoRone & \nHPiZeroOneOneAffineRone & -- & \nHMixOneOneScaleRone \\
13 & -- & \nHPiFiveOneThreeScaleRone & \nHPiFiveOneThreeOrthoRone & \nHPiFiveOneThreeAffineRone & -- & \nHPiZeroOneThreeScaleRone & \nHPiZeroOneThreeOrthoRone & \nHPiZeroOneThreeAffineRone & -- & \nHMixOneThreeScaleRone \\
15 & -- & \nHPiFiveOneFiveScaleRone & \nHPiFiveOneFiveOrthoRone & \nHPiFiveOneFiveAffineRone & -- & \nHPiZeroOneFiveScaleRone & \nHPiZeroOneFiveOrthoRone & \nHPiZeroOneFiveAffineRone & -- & \nHMixOneFiveScaleRone \\
16 & -- & \nHPiFiveOneSixScaleRone & \nHPiFiveOneSixOrthoRone & \nHPiFiveOneSixAffineRone & -- & \nHPiZeroOneSixScaleRone & \nHPiZeroOneSixOrthoRone & \nHPiZeroOneSixAffineRone & -- & \nHMixOneSixScaleRone \\
17 & -- & \nHPiFiveOneSevenScaleRone & \nHPiFiveOneSevenOrthoRone & \nHPiFiveOneSevenAffineRone & -- & \nHPiZeroOneSevenScaleRone & \nHPiZeroOneSevenOrthoRone & \nHPiZeroOneSevenAffineRone & -- & \nHMixOneSevenScaleRone \\
\bottomrule
\end{tabular}}
\end{table}

\section{Evaluation protocol}
\label{app:registry}

\paragraph{Splits.}
We sort the 5{,}000 COCO val2017 ids and shuffle them with Python's \texttt{random.Random(0)}. The first 200 images are used only to fit maps, the next 300 for validation, and the next 1{,}500 form the first test set (three folds of 500). A second set (positions 2{,}600 to 4{,}099, three folds of 500) and a third (positions 4{,}100 to 4{,}999, three folds of \thNFold) were each checked for overlap with every earlier split and before any run on them. We fixed the stitch depth (block 9, the middle of the stack) and the first stitch maps on 64 fitting images, before any validation or test output existed.

\paragraph{Pre-registration and decision rule.}
Each gated experiment's criteria were frozen before its outputs. A test passes if the mean CIDEr-D effect over baseline is at least 10 and exceeds the larger fold SD of method and baseline, every control lies further from the method than that spread, and the method meets a floor showing it operated (for a stitch, R@1 of at least 5\%). The caption-trained-map tests gate R@1 (a gain of at least 5 points over the shuffled-pair map) and the probe test gates object mAP (a drop of at least 5 points). Two further outcomes are possible: \emph{mechanism not realised}, when the method misses its floor, and \emph{control explains}, when a control comes within the fold spread of the method. Tests on the second and third sets were registered after reading earlier sets and are replications on fresh images. The supplement contains every pre-registration and all test predictions.

\paragraph{Amendments.}
Before scoring any test output we made two amendments. \emph{A1}: any $\pi_0$ hybrid $H^{\pi_0}_\ell$ ($\ell\ge1$, any closed-form map) whose fold means reach both a CIDEr-D gain of 10 over native $\pi_0$ and R@1 of 5\% is reported as partial linear recovery. \emph{A2}: every gated contrast is also computed outside Karpathy restval (\cref{app:clean}).

\subsection{COCO exposure}
\label{app:clean}
Of the 1{,}500 first-set test images, 1{,}164 are in Karpathy restval, the usual training split for COCO caption fine-tunes, including PaliGemma-mix's COCO transfer~\citep{beyer2024paligemma}; the other 336 are in Karpathy val and test. PaliGemma-pt's pretraining mixture does not list COCO captions, while $\pi_{0.5}$'s co-training includes COCO captioning from an unknown split~\citep{black2025pi05}. We keep a contrast only if its 95\% CI excludes zero on all images and on the \ciCleanN{} images outside restval (\cref{tab:clean}). All gated contrasts do. The one exception among descriptive contrasts is the one-scalar hybrid's R@1 advantage over corrected native $\pi_{0.5}$, whose interval touches zero outside restval.

\begin{table}[h]
\centering
\small
\caption{\textbf{Bootstrap contrasts on all images and outside restval.}
First-arm minus second-arm CIDEr-D ($\times100$) with 95\% CIs from 10{,}000 paired image-bootstrap resamples; the last block gives R@1 differences in percentage points. Gate names the pre-registered experiment; ``--'' marks a descriptive contrast. ``Masked'' masks the 64 padded head rows (\cref{app:pad}).}
\label{tab:clean}
\setlength{\tabcolsep}{4pt}
\resizebox{\linewidth}{!}{%
\begin{tabular}{@{}llcc@{}}
\toprule
Contrast & Gate & All 1{,}500 & Outside restval \ciCleanN \\
\midrule
$H^{\pi_{0.5}}_9$ one-scalar $-$ $\pi_{0.5}$ native & E1-scale & \civ{HPiFiveNineScaleVsNatPiFive} & \civ{CleanHPiFiveNineScaleVsNatPiFive} \\
$H^{\pi_{0.5}}_9$ one-scalar $-$ its noise control & E1-scale & \civ{HPiFiveNineScaleVsHPiFiveNineNoiseScale} & \civ{CleanHPiFiveNineScaleVsHPiFiveNineNoiseScale} \\
$H^{\pi_{0.5}}_9$ one-scalar $-$ mismatched refs. & E1-scale & \civ{HPiFiveNineScaleVsHPiFiveNineScaleMism} & \civ{CleanHPiFiveNineScaleVsHPiFiveNineScaleMism} \\
$H^{\pi_{0.5}}_9$ Procrustes $-$ shuffled-pair fit & E4 & \civ{HPiFiveNineOrthoVsHPiFiveNineOrthoShuf} & \civ{CleanHPiFiveNineOrthoVsHPiFiveNineOrthoShuf} \\
PaliGemma-pt $-$ $R^{\pi_{0.5}}_{17}$ & E5 & \civ{PgVsRPiFiveOneSevenId} & \civ{CleanPgVsRPiFiveOneSevenId} \\
$R^{\pi_0}_{17}$ $-$ $R^{\pi_{0.5}}_{17}$ & E5 & \civ{RPiZeroOneSevenIdVsRPiFiveOneSevenId} & \civ{CleanRPiZeroOneSevenIdVsRPiFiveOneSevenId} \\
$\pi_{0.5}$ asked $-$ $\pi_{0.5}$ \texttt{caption en} & E6 & \civ{QVsCaptionEn} & \civ{QVsCaptionEnClean} \\
$H^{\pi_{0.5}}_9$ one-scalar $-$ $\pi_{0.5}$ native, masked & E7 & \civ{ScaleVsPadNat} & \civ{CleanScaleVsPadNat} \\
$H^{\pi_{0.5}}_9$ $-$ $H^{\pi_0}_9$, Procrustes & -- & \civ{HPiFiveNineOrthoVsHPiZeroNineOrtho} & \civ{CleanHPiFiveNineOrthoVsHPiZeroNineOrtho} \\
$\pi_{0.5}$ FAST ids masked $-$ unmasked & -- & \civ{NatPiFiveMaskFastVsNatPiFive} & \civ{CleanNatPiFiveMaskFastVsNatPiFive} \\
\midrule
\multicolumn{4}{@{}l}{\emph{R@1 (percentage points)}} \\
$H^{\pi_{0.5}}_9$ one-scalar $-$ $\pi_{0.5}$ native, masked & -- & \civ{RoneHPiFiveNineScaleVsNatPiFiveMaskPadCorr} & \civ{RoneCleanHPiFiveNineScaleVsNatPiFiveMaskPadCorr} \\
$H^{\pi_{0.5}}_9$ one-scalar $-$ its noise control & -- & \civ{RoneHPiFiveNineScaleVsHPiFiveNineNoiseScale} & \civ{RoneCleanHPiFiveNineScaleVsHPiFiveNineNoiseScale} \\
$H^{\pi_{0.5}}_9$ $-$ $H^{\pi_0}_9$, Procrustes & -- & \civ{RoneHPiFiveNineOrthoVsHPiZeroNineOrtho} & \civ{RoneCleanHPiFiveNineOrthoVsHPiZeroNineOrtho} \\
\bottomrule
\end{tabular}}
\end{table}

\subsection{Padded head rows}
\label{app:pad}
VLA checkpoints have 257{,}152 embedding rows; we zero-pad the tied embedding and head by 64 rows to match the parent's 257{,}216. These rows have no tokenizer entry and decode to nothing, yet native $\pi_{0.5}$ emits them for 12\% of its generated tokens under \texttt{caption en} and 30\% under the question prompt (validation), deleting words and cutting captions short. Hybrids $H^v_\ell$ use PaliGemma's own head and are unaffected. We found this after the first-set reads and registered E7 before re-running with the rows masked to $-\infty$: masking raises native $\pi_{0.5}$ from \nNatPiFiveCider{} to \nPadNatPiFiveMaskPadCider{} CIDEr-D, and the one-scalar hybrid still gains \civ{ScaleVsPadNat} over it. We keep every registered number as read, with corrected numbers beside it.

\section{Maps and controls}

\subsection{Map solutions and configuration}
\label{app:maps}
\label{app:config}
Let $X,Y\in\mathbb{R}^{n\times d}$ be the source and target residuals after block $\ell$ on the same $n$ token positions, with column means $\mu_X,\mu_Y$ and centred forms $\bar X,\bar Y$. For the SVD $\bar X^{\top}\bar Y=U\Sigma V^{\top}$, the least-squares Procrustes solution~\citep{schonemann1966procrustes,schonemann1970fitting} is
\begin{equation}
\label{eq:procrustes}
Q=UV^{\top},\qquad s=\frac{\mathrm{tr}\,\Sigma}{\lVert\bar X\rVert_F^{2}},\qquad b=\mu_Y-s\,\mu_X Q ,
\end{equation}
and the ridge affine solution is
\begin{equation}
\label{eq:ridge}
W=\bigl(\bar X^{\top}\bar X+\lambda I\bigr)^{-1}\bar X^{\top}\bar Y,\qquad \lambda=10^{-2}\,\mathrm{tr}\bigl(\bar X^{\top}\bar X\bigr)/d,\qquad b=\mu_Y-\mu_X W .
\end{equation}
\Cref{tab:config} lists the remaining settings.

\label{app:fastmask}
To test whether action tokens crowd out words, the FAST mask sets the logits of the 2{,}048 \texttt{openpi} FAST ids (254{,}976 to 257{,}023) to $-\infty$ at every step, with a control mask on as many adjacent ids. It leaves native $\pi_{0.5}$'s CIDEr-D essentially unchanged (\cref{tab:clean}).

\begin{table}[h]
\centering
\scriptsize
\caption{\textbf{Configuration} of closed-form maps, trained maps, content probes, decoding and scoring.}
\label{tab:config}
\begin{tabular}{@{}p{0.2\linewidth}p{0.76\linewidth}@{}}
\toprule
Object & Settings \\
\midrule
Closed-form maps & Fitted in float64 on the 200 fitting images, both models run on \texttt{caption en} plus the first reference caption (teacher-forced), at every non-padding position (image tokens, prompt, caption). One-scalar: ratio of median token norms. Procrustes: \cref{eq:procrustes}. Ridge affine: \cref{eq:ridge}. \\
Trained maps & $W$ ($2048\times2048$) and $b$ at block 9, float32, initialised from the ridge affine fit; model weights frozen. Teacher-forced caption cross-entropy through the parent's upper blocks, norm and head. 20{,}000 COCO train2017 images (1{,}000 held out for early stopping). AdamW, learning rate $10^{-4}$ with cosine decay, batch 32, 2 epochs. Controls: shuffled image--caption pairs; or the donor residual replaced by norm-matched Gaussian noise. \\
Content probes & Residual after block $\ell\in\{-1,\dots,17\}$, mean-pooled over the 256 image tokens. Ridge regression on 10{,}000 train2017 images, penalty chosen on 1{,}000 held-out images. Targets: the 80 COCO object labels (macro mAP) and the CLIP ViT-L/14-336 image embedding (R@1). Frozen before the  read. Random-block reference: Gemma block weights redrawn at the model's initializer scale, vision tower and projector kept. \\
Decoding & Greedy, bfloat16, at most 30 new tokens. \\
Scoring & CIDEr-D over 1- to 4-grams (PTB tokenizer, document frequencies from the scored fold's references); CLIP ViT-L/14-336 R@1 within each fold, ties counted against; paired image bootstrap, 10{,}000 resamples. \\
\bottomrule
\end{tabular}
\end{table}

\subsection{Content-free controls}
\label{app:grey}
\label{app:noise}
We check that captions need the image in three ways (\cref{tab:grey,tab:noise}). \emph{Grey images} replace each image with mid-grey while keeping the prompt, maps and decoding: every arm scores near zero CIDEr-D with chance R@1 (\nGreyPgRone\%). Repeated as a gated test on the second set, the block-9 ridge affine hybrid scores \nFreshGreyHPiFiveNineAffineCider{} CIDEr-D on grey images against \nFreshCapHPiFiveNineAffineCider{} on real ones. \emph{Noise stitches}, which replace the whole mapped residual with norm-matched noise, score near zero at every depth tested, and shuffled-pair fits stay low, so the parent's upper blocks do not caption from a content-free state. Finally, \emph{longer decoding} (60 tokens) leaves native $\pi_{0.5}$ at \nLenSixtyNatPiFiveCider{} CIDEr-D, so truncation does not explain its low score under \texttt{caption en}.

\begin{table}[h]
\centering
\small
\caption{\textbf{Grey images and longer decoding} (validation, 300 images; R@1 chance 0.33\%). Grey rows replace each image with mid-grey; 60-token rows use real images with a longer decoding limit.}
\label{tab:grey}
\begin{tabular}{@{}llcccc@{}}
\toprule
Run & Model & CIDEr-D & Mismatched-ref. & R@1 & Empty \\
\midrule
Grey & PaliGemma-pt & \nGreyPgCider & \nGreyPgMism & \nGreyPgRone & \nGreyPgEmpty \\
Grey & $H^{\pi_{0.5}}_9$, one-scalar & \nGreyHPiFiveNineScaleCider & \nGreyHPiFiveNineScaleMism & \nGreyHPiFiveNineScaleRone & \nGreyHPiFiveNineScaleEmpty \\
Grey & $H^{\pi_{0.5}}_9$, Procrustes & \nGreyHPiFiveNineOrthoCider & \nGreyHPiFiveNineOrthoMism & \nGreyHPiFiveNineOrthoRone & \nGreyHPiFiveNineOrthoEmpty \\
Grey & $H^{\pi_{0.5}}_9$, ridge affine & \nGreyHPiFiveNineAffineCider & \nGreyHPiFiveNineAffineMism & \nGreyHPiFiveNineAffineRone & \nGreyHPiFiveNineAffineEmpty \\
Grey & $H^{\pi_0}_9$, Procrustes & \nGreyHPiZeroNineOrthoCider & \nGreyHPiZeroNineOrthoMism & \nGreyHPiZeroNineOrthoRone & \nGreyHPiZeroNineOrthoEmpty \\
Grey & $H^{\pi_0}_9$, ridge affine & \nGreyHPiZeroNineAffineCider & \nGreyHPiZeroNineAffineMism & \nGreyHPiZeroNineAffineRone & \nGreyHPiZeroNineAffineEmpty \\
\midrule
60 tokens & PaliGemma-pt & \nLenSixtyPgCider & \nLenSixtyPgMism & \nLenSixtyPgRone & \nLenSixtyPgEmpty \\
60 tokens & $\pi_{0.5}$ native & \nLenSixtyNatPiFiveCider & \nLenSixtyNatPiFiveMism & \nLenSixtyNatPiFiveRone & \nLenSixtyNatPiFiveEmpty \\
\bottomrule
\end{tabular}
\end{table}

\begin{table}[h]
\centering
\small
\caption{\textbf{Content-free controls at depths other than 9} (validation, 300 images). The last column gives the matching stitched hybrid's CIDEr-D on the first test set for reference.}
\label{tab:noise}
\begin{tabular}{@{}lcccc@{}}
\toprule
Control & Map & CIDEr-D (val) & R@1 (val) & Hybrid CIDEr-D (test) \\
\midrule
$H^{\pi_{0.5}}_1$, noise & identity & \nExNHPiFiveOneNoiseCider & \nExNHPiFiveOneNoiseRone & \nHPiFiveOneIdCider \\
$H^{\pi_{0.5}}_3$, noise & Procrustes & \nExNHPiFiveThreeNoiseOrthoCider & \nExNHPiFiveThreeNoiseOrthoRone & \nHPiFiveThreeOrthoCider \\
$H^{\pi_{0.5}}_5$, noise & Procrustes & \nExNHPiFiveFiveNoiseOrthoCider & \nExNHPiFiveFiveNoiseOrthoRone & \nHPiFiveFiveOrthoCider \\
$H^{\pi_{0.5}}_7$, noise & Procrustes & \nExNHPiFiveSevenNoiseOrthoCider & \nExNHPiFiveSevenNoiseOrthoRone & \nHPiFiveSevenOrthoCider \\
$H^{\pi_{0.5}}_{16}$, noise & ridge affine & \nExNHPiFiveOneSixNoiseAffineCider & \nExNHPiFiveOneSixNoiseAffineRone & \nHPiFiveOneSixAffineCider \\
$H^{\pi_{0.5}}_{17}$, noise & ridge affine & \nExNHPiFiveOneSevenNoiseAffineCider & \nExNHPiFiveOneSevenNoiseAffineRone & \nHPiFiveOneSevenAffineCider \\
$H^{\pi_0}_5$, noise & ridge affine & \nExNHPiZeroFiveNoiseAffineCider & \nExNHPiZeroFiveNoiseAffineRone & \nHPiZeroFiveAffineCider \\
$H^{\pi_0}_7$, noise & ridge affine & \nExNHPiZeroSevenNoiseAffineCider & \nExNHPiZeroSevenNoiseAffineRone & \nHPiZeroSevenAffineCider \\
\midrule
$H^{\pi_{0.5}}_3$, shuffled-pair fit & Procrustes & \nExNHPiFiveThreeOrthoShufCider & \nExNHPiFiveThreeOrthoShufRone & \nHPiFiveThreeOrthoCider \\
$H^{\pi_{0.5}}_{17}$, shuffled-pair fit & ridge affine & \nExNHPiFiveOneSevenAffineShufCider & \nExNHPiFiveOneSevenAffineShufRone & \nHPiFiveOneSevenAffineCider \\
\bottomrule
\end{tabular}
\end{table}

\section{Readout: norm versus head}
\label{app:readout}
The readout swap $R^v_{17}$ replaces PaliGemma's final norm and head together; \cref{tab:readout} swaps each part alone (validation, exploratory). $\pi_{0.5}$'s norm alone leaves PaliGemma captioning, while its head alone drops CIDEr-D to \nExRhPiFiveMOneIdCider; $\pi_0$'s and PaliGemma-mix's heads keep \nExRhPiZeroMOneIdCider{} and \nExRhMixMOneIdCider. A gated replication on the second set passed: norm only gives \nFreshCapRnPiFiveMOneIdMaskPadCider{} CIDEr-D and head only \nFreshCapRhPiFiveMOneIdMaskPadCider, against \nFreshCapPgMaskPadCider{} for PaliGemma-pt.

With $\pi_{0.5}$'s full readout, 97\% of generated tokens are ``Sub'' (id 3351). Masking FAST ids leaves this unchanged, so the head is not failing by preferring action tokens. Masking ``Sub'' moves the collapse to ``pick'' (87\% of tokens), and the gated test on the second set confirms the swap still does not caption (\nFreshCapRPiFiveOneSevenIdMaskSubpadCider{} CIDEr-D, against \nFreshCapRPiZeroOneSevenIdMaskSubpadCider{} for $\pi_0$'s readout under the same mask). Both tokens may begin the subtask text $\pi_{0.5}$ was trained to predict~\citep{black2025pi05}; we did not test this. Over the whole head, scale-invariant distances from the parent are \wsPiFiveHead{} for $\pi_{0.5}$, \wsPiZeroHead{} for $\pi_0$ and \wsMixHead{} for PaliGemma-mix (\cref{tab:weights}).

\begin{table}[h]
\centering
\small
\caption{\textbf{Separate norm and head swaps} into PaliGemma-pt (validation, 300 images). Weight change is each part's relative Frobenius change from PaliGemma-pt.}
\label{tab:readout}
\begin{tabular}{@{}lcccccc@{}}
\toprule
& \multicolumn{2}{c}{Norm only} & \multicolumn{2}{c}{Head only} & \multicolumn{2}{c}{Weight change} \\
\cmidrule(lr){2-3}\cmidrule(lr){4-5}\cmidrule(l){6-7}
Source of the part & CIDEr-D $\uparrow$ & R@1 $\uparrow$ & CIDEr-D $\uparrow$ & R@1 $\uparrow$ & Norm & Head \\
\midrule
$\pi_{0.5}$ & \nExRnPiFiveMOneIdCider & \nExRnPiFiveMOneIdRone & \nExRhPiFiveMOneIdCider & \nExRhPiFiveMOneIdRone & \wPiFiveNorm & \wPiFiveHead \\
$\pi_0$ & \nExRnPiZeroMOneIdCider & \nExRnPiZeroMOneIdRone & \nExRhPiZeroMOneIdCider & \nExRhPiZeroMOneIdRone & \wPiZeroNorm & \wPiZeroHead \\
PaliGemma-mix & \nExRnMixMOneIdCider & \nExRnMixMOneIdRone & \nExRhMixMOneIdCider & \nExRhMixMOneIdRone & \wMixNorm & \wMixHead \\
\bottomrule
\end{tabular}
\end{table}

\section{Is \texorpdfstring{$\pi_0$}{pi0}'s last block the cause?}
\label{app:block17}
\label{app:mirror}
\label{app:third}
Adding $\pi_0$'s block 17 in front of $\pi_0$'s readout stops PaliGemma captioning. In gated tests on the second set, $R^{\pi_0}_{16}$ scores \nFreshCapRPiZeroOneSixScaleMaskPadCider{} CIDEr-D with one scalar and \nFreshCapRPiZeroOneSixIdMaskPadCider{} with the identity, against \nFreshCapRPiZeroOneSevenIdMaskPadCider{} for $R^{\pi_0}_{17}$, while PaliGemma-mix's block 17 in the same place keeps \nFreshCapRMixOneSixScaleMaskPadCider{} and \nFreshCapRMixOneSixIdMaskPadCider. On the fitting images, $\pi_0$'s block 17 raises the median token norm about 20-fold (647 to 12{,}679), where PaliGemma's lowers it slightly; at image tokens it largely overwrites the residual, and it writes the same unrelated vocabulary as native $\pi_0$.

Two findings stop us from calling block 17 the cause. First, the effect is not specific to $\pi_0$. On the third set, $\pi_0$'s whole block 17 alone, with PaliGemma's own readout, scores \thCapBOneSevenPiZeroOneSixIdMaskPadCider{} against PaliGemma's \thCapPgMaskPadCider; but $\pi_{0.5}$'s block 17, which moved \thBlockSevenDispRatioPiFive{} times as far, scores \thCapBOneSevenPiFiveOneSixIdMaskPadCider{} too. Likewise, the parts of $\pi_0$'s block 17 that receive no gradient under its published objective (\cref{app:gradpath}) impair captioning (\thCapSNogradPiZeroOneSixIdMaskPadCider{} against \thCapRPiZeroOneSevenIdMaskPadCider), but size-matched controls do too (\thCapSMNogradPiFiveOneSixIdMaskPadCider{} and \thCapSMNogradMixOneSixIdMaskPadCider). Second, the loss is not confined to the top: $H^{\pi_0}_{16}$, which keeps PaliGemma's block 17 and readout, scores at most \nHPiZeroOneSixAffineCider{} CIDEr-D under any map, and resetting block 17 inside $\pi_0$ to the parent's does not restore captions (\cref{tab:w1val}). These resets are not clean tests, however, since they also abolish $\pi_{0.5}$'s question-prompt captions.

\begin{table}[h]
\centering
\scriptsize
\caption{\textbf{Block 17 interventions within each model} (validation, exploratory). CIDEr-D / R@1 (\%) on 300 images under \texttt{caption en}, except $\pi_{0.5}$ (question prompt) and mix (documented prompt format, \cref{app:mixprompt}). The last column is $\pi_0$'s teacher-forced caption cross-entropy (nats per token). -- means not run.}
\label{tab:w1val}
\resizebox{\linewidth}{!}{
\begin{tabular}{@{}lccccc@{}}
\toprule
Intervention & $\pi_0$ & $\pi_{0.5}$ (question) & mix (documented prompt) & PaliGemma-pt & $\pi_0$ CE \\
\midrule
native model & 0.0 / 0.0 & 126.4 / 59.7 & 143.4 / 70.7 & 58.2 / 70.0 & 30.8 \\
(a) block 17 replaced by the parent's & 0.0 / 0.7 & 0.0 / 0.3 & 126.3 / 71.7 & -- & 16.0 \\
(a$'$) block 17, final norm and head replaced & 0.0 / 0.7 & 0.2 / 2.7 & 98.8 / 74.0 & -- & 17.8 \\
(b) no-gradient subset and final norm replaced & 0.0 / 0.0 & 0.0 / 0.3 & 125.5 / 73.7 & -- & 9.9 \\
(c) block 17 skipped & 0.0 / 0.0 & 0.0 / 0.3 & 1.8 / 2.0 & 0.0 / 0.3 & 57.9 \\
(h) parent's vision tower, projector and embeddings & 0.0 / 0.3 & -- & -- & -- & 29.0 \\
(h + a$'$) both & 0.0 / 0.7 & -- & -- & -- & -- \\
\bottomrule
\end{tabular}
}
\end{table}

\section{Content probes and trained maps}
\label{app:explore_probes}
\label{app:explore_trained}
\begin{figure}[h]
\centering
\includegraphics[width=\linewidth]{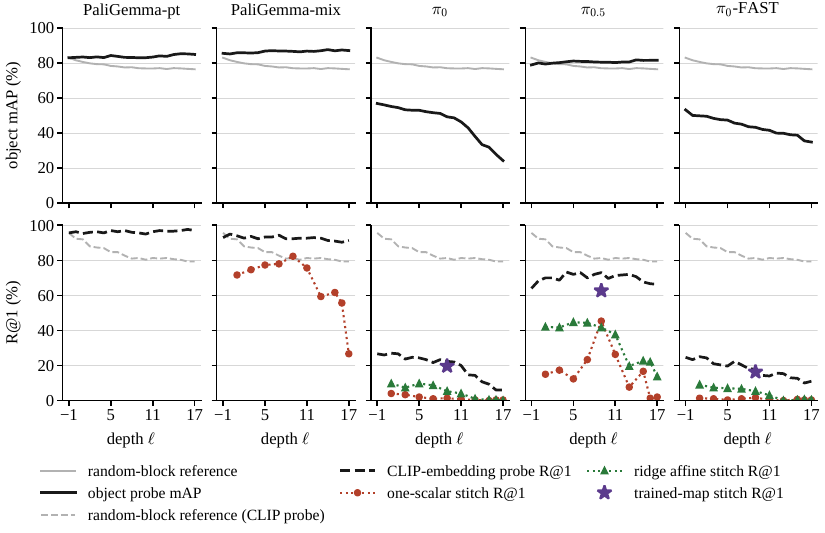}
\caption{\textbf{Linear content probes across depth} (validation, exploratory). Top: object mAP on mean-pooled image tokens; the random-block reference is grey. Bottom: CLIP-embedding-probe R@1 (dashed) with stitched-caption R@1 overlaid (markers); these are different quantities.}
\label{fig:probes}
\end{figure}

\paragraph{Probes.}
Linear probes on mean-pooled image tokens (\cref{tab:config}) show that object labels remain about as decodable from $\pi_{0.5}$ and PaliGemma-mix as from the parent, but are less decodable from $\pi_0$ and $\pi_0$-FAST, already at the input stage and more so with depth (\cref{fig:probes,tab:thirdprobe}). In the pre-registered test on the third set, $\pi_0$'s block-9 mean-fold mAP is \thProbePiZeroNineObj{} against \thProbePgNineObj{} for PaliGemma-pt (pooled difference \thci{ETwoFiveVsProbePgNine}), below even the random-block reference (\thProbeRandNineObj).

\paragraph{Caption-trained maps.}
For PaliGemma-pt itself, training the block-9 map raises CIDEr-D at about the same R@1, so for trained maps CIDEr-D mostly reflects COCO caption style and R@1 is the informative measure. On the third set, the trained map reaches \thCapHPiZeroNineTrainedRone\% R@1 for $\pi_0$ against \thCapHPiZeroNineTrainedShufRone\% for the shuffled-pair map, and \thCapHPiFastNineTrainedRone\% against \thCapHPiFastNineTrainedShufRone\% for $\pi_0$-FAST; both pre-registered tests passed. The same training gives \thCapHPiFiveNineTrainedRone\% for $\pi_{0.5}$ and \thCapHPgNineTrainedRone\% for PaliGemma-pt's own lower blocks, so the parent reads far less from $\pi_0$ and $\pi_0$-FAST than from $\pi_{0.5}$.

\begin{table}[h]
\centering
\small
\caption{\textbf{Probe scores on the third set.} Mean-fold object mAP (\%) and CLIP-probe R@1 (\%, among each fold's \thNFold{} images). Only the block-9 object-mAP cells of PaliGemma-pt, $\pi_0$ and the random blocks are gated; the rest are descriptive.}
\label{tab:thirdprobe}
\begin{tabular}{@{}lcccccc@{}}
\toprule
 & \multicolumn{3}{c}{object mAP} & \multicolumn{3}{c}{CLIP-probe R@1} \\
\cmidrule(lr){2-4}\cmidrule(l){5-7}
Model & $\ell=-1$ & $\ell=9$ & $\ell=17$ & $\ell=-1$ & $\ell=9$ & $\ell=17$ \\
\midrule
PaliGemma-pt & \thProbePgMOneObj & \thProbePgNineObj & \thProbePgOneSevenObj & \thProbePgMOneClip & \thProbePgNineClip & \thProbePgOneSevenClip \\
PaliGemma-mix & \thProbeMixMOneObj & \thProbeMixNineObj & \thProbeMixOneSevenObj & \thProbeMixMOneClip & \thProbeMixNineClip & \thProbeMixOneSevenClip \\
$\pi_{0.5}$ & \thProbePiFiveMOneObj & \thProbePiFiveNineObj & \thProbePiFiveOneSevenObj & \thProbePiFiveMOneClip & \thProbePiFiveNineClip & \thProbePiFiveOneSevenClip \\
$\pi_0$ & \thProbePiZeroMOneObj & \thProbePiZeroNineObj & \thProbePiZeroOneSevenObj & \thProbePiZeroMOneClip & \thProbePiZeroNineClip & \thProbePiZeroOneSevenClip \\
$\pi_0$-FAST & \thProbePiFastMOneObj & \thProbePiFastNineObj & \thProbePiFastOneSevenObj & \thProbePiFastMOneClip & \thProbePiFastNineClip & \thProbePiFastOneSevenClip \\
random Gemma blocks & \thProbeRandMOneObj & \thProbeRandNineObj & \thProbeRandOneSevenObj & \thProbeRandMOneClip & \thProbeRandNineClip & \thProbeRandOneSevenClip \\
\bottomrule
\end{tabular}
\end{table}

\section{Prompt sensitivity}
\label{app:prompt}
Neither VLA was trained with PaliGemma's \texttt{caption en} prefix, so we compared four other prompts on the validation images (\cref{tab:prompt}). \emph{What is in this image?} gives native $\pi_{0.5}$ its highest CIDEr-D (\nPromptQuestionNatPiFiveCider), while native $\pi_0$ scores \nPromptQuestionNatPiZeroCider{} under every prompt. Because selecting among four prompts inflates the validation gap, we registered the question-versus-\texttt{caption en} comparison before running it on the test set, where it passed.

\label{app:mixprompt}
\emph{PaliGemma-mix's prompt format.} Our prompt tokenizes to [BOS, ``\textbackslash n'', ``caption'', `` en'', ``\textbackslash n\textbackslash n''], while PaliGemma's documented format is [BOS, ``caption'', `` en'', ``\textbackslash n'']. Every model and hybrid gets the same prompt. Under ours, PaliGemma-mix writes long ``In this image we can see\dots'' descriptions; under its documented format it captions well (\woCanonNatMixCider{} CIDEr-D on validation), so it remains a valid positive control. Controls that put mix's block 17 or readout into PaliGemma use the shared prompt and are unaffected.

\begin{table}[h]
\centering
\small
\caption{\textbf{Captioning with alternative prompts} (validation, 300 images). CIDEr-D / R@1 (\%). ``$\backslash$n'' denotes a newline; $H^{\pi_{0.5}}_9$ uses the Procrustes map.}
\label{tab:prompt}
\setlength{\tabcolsep}{4pt}
\resizebox{\linewidth}{!}{%
\begin{tabular}{@{}lcccc@{}}
\toprule
Prompt & PaliGemma-pt & $\pi_{0.5}$ native & $\pi_0$ native & $H^{\pi_{0.5}}_9$ \\
\midrule
\texttt{describe the image.$\backslash$n} & \nPromptDescribePgCider{} / \nPromptDescribePgRone & \nPromptDescribeNatPiFiveCider{} / \nPromptDescribeNatPiFiveRone & \nPromptDescribeNatPiZeroCider{} / \nPromptDescribeNatPiZeroRone & \nPromptDescribeHPiFiveNineOrthoCider{} / \nPromptDescribeHPiFiveNineOrthoRone \\
\texttt{What is in this image?$\backslash$n} & \nPromptQuestionPgCider{} / \nPromptQuestionPgRone & \nPromptQuestionNatPiFiveCider{} / \nPromptQuestionNatPiFiveRone & \nPromptQuestionNatPiZeroCider{} / \nPromptQuestionNatPiZeroRone & \nPromptQuestionHPiFiveNineOrthoCider{} / \nPromptQuestionHPiFiveNineOrthoRone \\
\texttt{caption en} (no newline) & \nPromptNoNewlinePgCider{} / \nPromptNoNewlinePgRone & \nPromptNoNewlineNatPiFiveCider{} / \nPromptNoNewlineNatPiFiveRone & \nPromptNoNewlineNatPiZeroCider{} / \nPromptNoNewlineNatPiZeroRone & \nPromptNoNewlineHPiFiveNineOrthoCider{} / \nPromptNoNewlineHPiFiveNineOrthoRone \\
\texttt{Describe this image in one sentence.$\backslash$n} & \nPromptSentencePgCider{} / \nPromptSentencePgRone & \nPromptSentenceNatPiFiveCider{} / \nPromptSentenceNatPiFiveRone & \nPromptSentenceNatPiZeroCider{} / \nPromptSentenceNatPiZeroRone & \nPromptSentenceHPiFiveNineOrthoCider{} / \nPromptSentenceHPiFiveNineOrthoRone \\
\bottomrule
\end{tabular}}
\end{table}

\section{Crosscoder calibration}
\label{app:crosscoder}
\label{app:ccmix}
We train standard pairwise BatchTopK crosscoders~\citep{bussmann2024batchtopk,jiralerspong2026dfc} with 65{,}536 features on image-token residuals at Gemma block 13, from 4{,}000 MM-OR surgical video frames~\citep{ozsoy2025mmor}. A feature is exclusive to model $A$ if its relative decoder norm $r_f=\lVert d^A_f\rVert/(\lVert d^A_f\rVert+\lVert d^B_f\rVert)$ exceeds 0.9. Seeds 0 and 3 completed for every pair.

Against PaliGemma, $\pi_0$ has more parent-exclusive features than $\pi_{0.5}$ in both seeds (\cref{tab:crosscoder}). To ask whether this reflects lost captioning, we calibrate against PaliGemma-mix, a fine-tune that still captions, requiring $\pi_0$'s count to exceed mix's by at least 50. Over seeds 0 and 3 the means are \ccMixTwoSeedPiZero{} for $\pi_0$ and \ccMixTwoSeedMix{} for mix, an effect of \ccMixTwoSeedEffect{} that passes by half a feature; at a stricter threshold ($r_f>0.933$) the seed-3 ordering reverses. A fine-tune that still captions thus comes close to mute $\pi_0$, so the counts rank model pairs but cannot locate the loss. The counts also do not follow weight change: mix's Gemma blocks moved least (\wMixAllblocks{} relative Frobenius norm) yet it has more parent-exclusive features than $\pi_{0.5}$, whose blocks moved most (\wPiFiveAllblocks).

\begin{figure}[h]
\centering
\includegraphics[width=\linewidth]{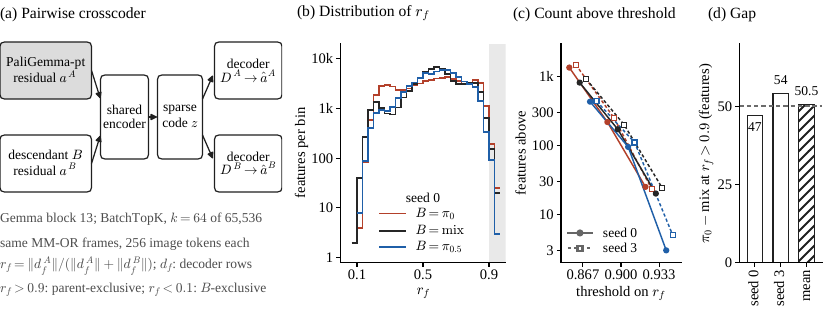}
\caption{\textbf{Crosscoder distributions and parent-exclusive counts.}
(a) The pairwise crosscoder. (b) Distribution of $r_f$ over all 65{,}536 features (seed 0); shading marks $r_f>0.9$. (c) Counts above 0.9 and one bin either side. (d) $\pi_0$ minus mix counts at $r_f>0.9$ per seed and their mean; the dashed line is the registered margin of 50.}
\label{fig:crosscoder}
\end{figure}

\begin{table}[h]
\centering
\small
\caption{\textbf{Exclusive crosscoder features on MM-OR activations.} $A$-only and $B$-only count features with $r_f>0.9$ and $r_f<0.1$.}
\label{tab:crosscoder}
\begin{tabular}{@{}llccc@{}}
\toprule
Site & Pair ($A$ vs.\ $B$) & Seed & $A$-only & $B$-only \\
\midrule
Gemma block 13 & PaliGemma vs.\ $\pi_0$ & 0 & \ccGemmaPgPiZeroSeedZeroExcl & \ccGemmaPgPiZeroSeedZeroDescExcl \\
Gemma block 13 & PaliGemma vs.\ $\pi_0$ & 3 & \ccGemmaPgPiZeroSeedThreeExcl & \ccGemmaPgPiZeroSeedThreeDescExcl \\
Gemma block 13 & PaliGemma vs.\ $\pi_{0.5}$ & 0 & \ccGemmaPgPiFiveSeedZeroExcl & \ccGemmaPgPiFiveSeedZeroDescExcl \\
Gemma block 13 & PaliGemma vs.\ $\pi_{0.5}$ & 3 & \ccGemmaPgPiFiveSeedThreeExcl & \ccGemmaPgPiFiveSeedThreeDescExcl \\
Gemma block 13 & PaliGemma vs.\ mix & 0 & \ccGemmaPgMixSeedZeroExcl & \ccGemmaPgMixSeedZeroDescExcl \\
Gemma block 13 & PaliGemma vs.\ mix & 3 & \ccGemmaPgMixSeedThreeExcl & \ccGemmaPgMixSeedThreeDescExcl \\
\bottomrule
\end{tabular}
\end{table}

\section{Checkpoints, weights and gradient paths}
\label{app:gradpath}
\Cref{tab:gradpath} lists which backbone parts receive gradient under each published objective, read from \texttt{openpi}'s code. Under $\pi_0$'s flow-matching objective, the loss reads only the action expert, so in block 17 only the image and prompt tokens' keys, values and input norm receive gradient; block 17's query and output projections, post-attention norm and MLP, and the final norm receive none. Yet in the released $\pi_0$, every one of these tensors changed from \texttt{pt-224}, the MLP most of all, which \texttt{openpi}'s weight decay of $\gpWeightDecay$ cannot produce. This change is not shared with $\pi_{0.5}$ or $\pi_0$-FAST (offset cosines near zero), and we do not know its source. We therefore describe released checkpoints rather than published recipes. \Cref{tab:weights} gives distances from PaliGemma-pt for every model.

\begin{table}[h]
\centering
\small
\caption{\textbf{Backbone gradient paths under each recipe.}
\checkmark{} means gradient, -- none, and ``rows'' only the embedding rows of prompt tokens. $\pi_{0.5}$ (KI) follows the Knowledge Insulation paper~\citep{driess2025ki}, which has no released code.}
\label{tab:gradpath}
\begin{tabular}{@{}lcccc@{}}
\toprule
Backbone part & $\pi_0$ & $\pi_{0.5}$ (openpi) & $\pi_0$-FAST & $\pi_{0.5}$ (KI) \\
 & flow matching & flow matching & FAST tokens & FAST + web, KI \\
\midrule
vision tower + projector & \checkmark & \checkmark & \checkmark & \checkmark \\
embed/head (tied) & rows & rows & \checkmark & \checkmark \\
blocks 0--16, all parts & \checkmark & \checkmark & \checkmark & \checkmark \\
block 17 input\_layernorm & \checkmark & \checkmark & \checkmark & \checkmark \\
block 17 q\_proj & -- & -- & \checkmark & \checkmark \\
block 17 k\_proj & \checkmark & \checkmark & \checkmark & \checkmark \\
block 17 v\_proj & \checkmark & \checkmark & \checkmark & \checkmark \\
block 17 o\_proj & -- & -- & \checkmark & \checkmark \\
block 17 post\_attention\_layernorm & -- & -- & \checkmark & \checkmark \\
block 17 mlp gate\_proj & -- & -- & \checkmark & \checkmark \\
block 17 mlp up\_proj & -- & -- & \checkmark & \checkmark \\
block 17 mlp down\_proj & -- & -- & \checkmark & \checkmark \\
final norm & -- & -- & \checkmark & \checkmark \\
\bottomrule
\end{tabular}

\end{table}

\begin{table}[h]
\centering
\small
\caption{\textbf{Weight distances from PaliGemma-pt.}
Relative Frobenius norms of weight changes and scale-invariant distances (mean $\sqrt{1-\cos^2}$ per tensor, weighted by the parent tensor's squared norm), in float64.}
\label{tab:weights}
\resizebox{\linewidth}{!}{%
\begin{tabular}{@{}lcccccccc@{}}
\toprule
 & \multicolumn{2}{c}{Vision tower} & \multicolumn{2}{c}{Projector} & \multicolumn{2}{c}{Gemma blocks} & \multicolumn{2}{c}{Output head} \\
\cmidrule(lr){2-3}\cmidrule(lr){4-5}\cmidrule(lr){6-7}\cmidrule(l){8-9}
Descendant & rel.\ Frob. & scale-inv. & rel.\ Frob. & scale-inv. & rel.\ Frob. & scale-inv. & rel.\ Frob. & scale-inv. \\
\midrule
$\pi_{0.5}$ & \wvRelPiFiveSig & \wvSIPiFiveSig & \wvRelPiFiveProj & \wvSIPiFiveProj & \wPiFiveAllblocks & \wsPiFiveBlocks & \wPiFiveHead & \wsPiFiveHead \\
$\pi_0$ & \wvRelPiZeroSig & \wvSIPiZeroSig & \wvRelPiZeroProj & \wvSIPiZeroProj & \wPiZeroAllblocks & \wsPiZeroBlocks & \wPiZeroHead & \wsPiZeroHead \\
$\pi_0$-FAST & \wvRelPiFastSig & \wvSIPiFastSig & \wvRelPiFastProj & \wvSIPiFastProj & \wPiFastAllblocks & \wsPiFastBlocks & \wPiFastHead & \wsPiFastHead \\
PaliGemma-mix & \wvRelMixSig & \wvSIMixSig & \wvRelMixProj & \wvSIMixProj & \wMixAllblocks & \wsMixBlocks & \wMixHead & \wsMixHead \\
\bottomrule
\end{tabular}}
\end{table}

\paragraph{Loader check.}
\label{app:loadercheck}
We load $\pi_0$ and $\pi_{0.5}$ from LeRobot and $\pi_0$-FAST from \texttt{openpi}'s \texttt{pi0\_fast\_base} (the public \texttt{lerobot/pi0fast-base} checkpoint actually holds $\pi_{0.5}$'s backbone). Against \texttt{openpi}'s JAX implementation, every loaded tensor equals the released weights in bfloat16, and every block's cached keys and values at image and prompt positions agree to relative error at most $\lcPrefixMaxRelErr$. Image and prompt tokens never attend to action tokens, so dropping the action expert leaves their computation unchanged. A backward pass through \texttt{openpi}'s $\pi_0$ confirms the gradient path in \cref{tab:gradpath}.

\section{Qualitative examples}
\label{app:examples}
\begin{figure}[!htbp]
\centering
\includegraphics[width=\linewidth]{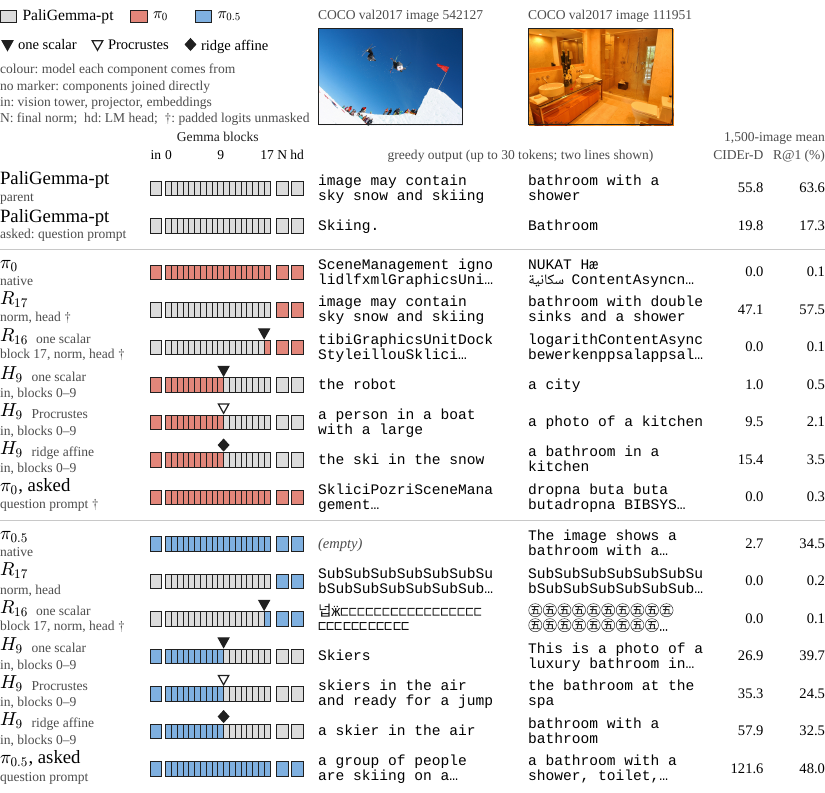}
\caption{\textbf{Captions for the next two test images.}
$R_{17}$ and $R_{16}$ run PaliGemma-pt through block 17 or 16, then the descendant; $H_9$ runs the descendant through block 9, a map, then PaliGemma-pt. $\dagger$: the descendant head's padded rows are unmasked (\cref{app:pad}). Right-hand means use 1{,}500 images. \emph{(empty)}: no token.}
\label{fig:examples}
\end{figure}

\Cref{fig:examples} continues \cref{fig:teaser} with the next two images of the first test fold, again without selection, and adds all three maps for each descendant's block-9 hybrid. On both images, all three $\pi_{0.5}$ hybrids $H_9$ name the main subjects, as does $\pi_0$'s readout swap $R_{17}$, whereas $\pi_0$'s $H_9$ does so only with the ridge affine map. Configurations that add $\pi_0$'s block 17, or put $\pi_{0.5}$'s readout on PaliGemma's blocks, write no caption.

\paragraph{Photo credits.}
The photos in \cref{fig:teaser,fig:examples} are COCO val2017 images~\citep{lin2014coco} from Flickr, shown unmodified (scaled only) under their Creative Commons licences.
\end{document}